\documentclass[10pt,journal,compsoc]{IEEEtran}

\usepackage[nocompress]{cite}
\usepackage{graphicx}
\usepackage{amsmath}
\usepackage{amssymb}
\usepackage{booktabs}
\usepackage{caption}
\usepackage{multirow}
\usepackage{subcaption}
\usepackage{xcolor}
\usepackage{array}
\usepackage{capt-of}
\usepackage[letterpaper=true,colorlinks,citecolor=blue,linkcolor=blue,urlcolor=blue]{hyperref}

\newcommand{\supppar}[1]{\par\vspace{2pt plus 1pt minus 1pt}\noindent\textbf{#1}}

\begin{document}
\bstctlcite{IEEEexample:BSTcontrol}

\title{FlexAvatar++: Reconstructing Animatable Gaussian Head Avatars from a Single Image}

\author{Cheng Peng,
        Zhuo Su,
        Liao Wang,
        Zhuo Chen,
        Chao Xu,
        Yuan Sun,
        Guanyi Chu,
        Zhaohu Li,
        Yufan Wang,
        Jingjing Zhao,
        Zheng Lv,
        Jingxiang Sun,
        Xuan Wang,
        and Yebin Liu,~\IEEEmembership{Member,~IEEE}
\IEEEcompsocitemizethanks{
\IEEEcompsocthanksitem Cheng Peng, Chao Xu, Jingxiang Sun, and Yebin Liu are with Tsinghua University.
\IEEEcompsocthanksitem Cheng Peng, Zhuo Su, Liao Wang, Zhuo Chen, Yuan Sun, Guanyi Chu, Zhaohu Li, Yufan Wang, Jingjing Zhao, Zheng Lv, and Xuan Wang are with ByteDance.
\IEEEcompsocthanksitem Cheng Peng, Zhuo Su, and Liao Wang contributed equally to this work.
\IEEEcompsocthanksitem Corresponding author: Zhuo Su, Yebin Liu.
\IEEEcompsocthanksitem A preliminary version of this work appeared in the Proceedings of the IEEE/CVF Conference on Computer Vision and Pattern Recognition (CVPR), 2026.
}
}

\markboth{}%
{Peng \MakeLowercase{\textit{et al.}}: FlexAvatar++}

\IEEEtitleabstractindextext{
\begin{abstract}
Building practical avatar creation systems from casually captured portraits remains challenging, as they must reconstruct photorealistic and animatable 3D head avatars while jointly satisfying identity fidelity, flexible acquisition, efficient creation without per-subject optimization, and real-time animation under limited input observations.
To address these challenges, we present \textbf{FlexAvatar++}, a practical single-image avatar creation framework that reconstructs animatable Gaussian head avatars from a casually captured portrait and supports real-time driving on mobile devices.
Our key idea is to convert under-constrained single-image reconstruction into better-conditioned multi-view reconstruction through a reconstruction-oriented multi-view synthesizer (RMS), which generates same-expression views under controlled cameras. A feed-forward reconstruction model aggregates these views into a UV-aligned latent representation and decodes a static Gaussian avatar. A lightweight UV-space dynamic branch then predicts position-map-guided expression residuals and decodes dynamic Gaussians for mobile real-time driving. We further build a large-scale hybrid data engine by combining captured 3D data with generated pseudo-4D data under hybrid supervision, improving identity diversity and robust generalization. 
Extensive experiments show that FlexAvatar++ achieves a strong balance among reconstruction fidelity, single-image usability, cross-identity generalization, and animation efficiency, outperforming existing methods in visual quality, 3D consistency, and real-time drivability.
Project page: \href{https://pengc02.github.io/flexavatarpp/}{https://pengc02.github.io/flexavatarpp/}.
\end{abstract}

\begin{IEEEkeywords}
3D head avatar, facial animation, Gaussian splatting, multi-view synthesis, single-image reconstruction
\end{IEEEkeywords}
}

\maketitle
\IEEEdisplaynontitleabstractindextext
\IEEEpeerreviewmaketitle

\begin{figure*}[t]
    \centering
    \includegraphics[width=\textwidth]{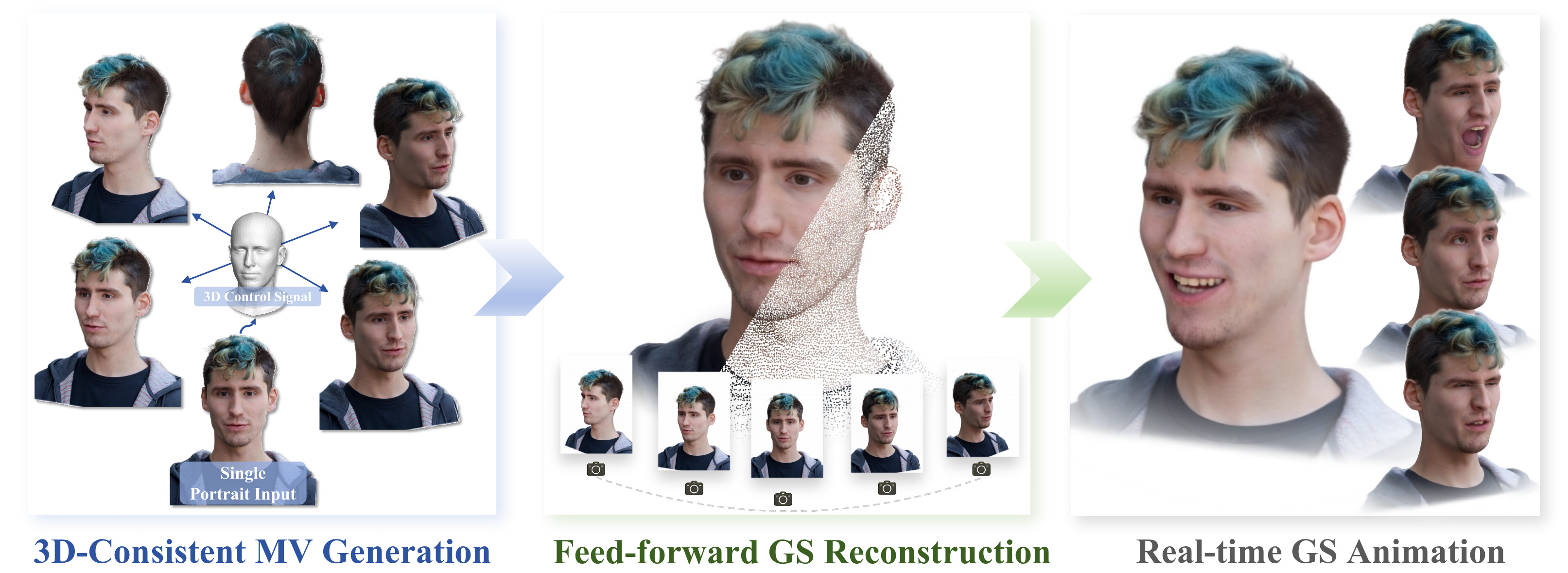}
    \caption{\textbf{FlexAvatar++} reconstructs high-fidelity animatable Gaussian head avatars from a single input image without user-provided camera parameters or expression labels. RMS generates same-expression multi-view observations under controlled cameras for reconstruction, after which the avatar supports detailed real-time 360$^\circ$ reenactment renderings. The reconstruction model delivers zero-shot results across diverse identities.}
    \label{fig:teaser}
\end{figure*}

\section{Introduction}
\label{sec:intro}
Virtual avatars are moving from controlled academic demonstrations toward practical deployment in immersive communication, telepresence, personalized gaming, and online education.
As a result, the goal is no longer to optimize visual quality in isolation, but to build systems that remain faithful, efficient, and usable under real-world constraints.
A practical avatar system should ideally combine \textbf{high-fidelity identity reconstruction}, \textbf{casual acquisition}, \textbf{efficient creation without per-subject optimization}, \textbf{real-time animation on mobile devices}, and \textbf{strong generalization to unseen individuals}.
However, these requirements are inherently difficult to satisfy together: methods that favor fidelity and 3D consistency often rely on controlled multi-view evidence and costly subject-specific optimization, whereas methods designed for flexible acquisition and scalable deployment may sacrifice geometric reliability or identity faithfulness.

Existing methods have made progress toward practical avatar creation from different directions, yet balancing the above requirements remains challenging.
Multi-view reconstruction methods~\cite{qian2024gaussianavatars,xu2023gaussianheadavatar,zielonka2023insta,zielonka2023d3ga,jiang2025reperformer,teotia2024gaussianheads} can achieve high identity fidelity and strong 3D consistency by exploiting dense observations, but they usually depend on calibrated capture setups or costly subject-specific optimization.
Feed-forward reconstruction models~\cite{he2025lam,Kirschstein2025avat3r,qiu2025lhm,kirschstein2026flexavatar} greatly improve creation efficiency, although reconstructing complete geometry and appearance from sparse observations remains challenging, particularly for identities and appearances poorly covered by their training data.
To compensate for missing observations, generative approaches synthesize additional views or videos before reconstruction.
CAP4D and MVP4D~\cite{taubner2024cap4d,taubner2025mvp4d} use these generated observations to reconstruct animatable avatars, but their multi-view generation and subject-specific optimization stages make avatar creation computationally demanding and require separate fitting for each new identity.
FaceLift~\cite{lyu2025facelift} improves reconstruction efficiency by combining multi-view diffusion with feed-forward Gaussian head reconstruction, but primarily targets static heads rather than learning a reusable motion model for direct, real-time expression control.
These advances motivate a framework that couples feed-forward identity reconstruction from synthesized multi-view observations with lightweight dynamic modeling, bringing together casual single-image acquisition, high-fidelity reconstruction, and detailed real-time animation on mobile devices.

These observations lead to two design principles for practical avatar reconstruction. 
First, faithful avatar reconstruction requires sufficiently complete and geometrically consistent observations. 
A single casually captured image provides only partial evidence of the head, leaving self-occluded regions and non-frontal geometry underconstrained. 
Thus, a practical reconstruction framework should compensate for missing viewpoints before decoding the avatar, so that identity geometry and appearance are recovered from richer and more reliable visual evidence rather than from the single input alone.
Second, identity reconstruction and expression-dependent motion should be modeled separately.
Identity reconstruction requires aggregating visual evidence to recover person-specific geometry and appearance, whereas animation requires efficiently updating this representation in response to changing expressions.
Separating these tasks allows the reconstructed identity representation to be reused during animation, providing a basis for detailed motion modeling without repeatedly performing identity reconstruction.

Based on these principles, we propose FlexAvatar++, a flexible framework for reconstructing animatable Gaussian head avatars from a single image (Fig.~\ref{fig:teaser}).
The user provides a single casually captured portrait, without a prescribed capture viewpoint or the need to supply camera parameters.
Given this single portrait, the main challenge is to provide the reconstruction model with sufficiently complete visual evidence without requiring additional user capture. To this end, we introduce a reconstruction-oriented multi-view synthesizer (RMS), which adapts a pretrained video generation model to transform a single portrait into camera-controlled and 3D-consistent views.
These synthesized views depict the same facial expression under controlled cameras, supplying both the observations and known camera parameters required by explicit multi-view reconstruction without additional user capture or camera annotations.

Given the RMS-synthesized views and their known camera parameters, FlexAvatar++ separates identity reconstruction and motion modeling into a static reconstruction branch and a dynamic animation branch, connected through a shared UV-aligned latent space and Gaussian decoder.
The static branch learns a feed-forward mapping from posed images to a UV-aligned latent representation, which is decoded into a static Gaussian avatar.
The UV-structured representation aggregates the same-expression multi-view observations into a shared UV space, supporting high-fidelity geometry and appearance reconstruction, while direct Gaussian decoding avoids costly per-subject optimization and enables fast feed-forward reconstruction.
For animation, the same UV latent space serves as an interface between the reconstructed identity and expression-dependent motion. The dynamic branch uses a lightweight UV-space CNN that takes spatially aligned FLAME position maps as geometric guidance and predicts expression-dependent latent residuals relative to a neutral reference obtained through latent neutralization. The shared decoder converts the updated latent into dynamic Gaussians for direct rendering, enabling detailed real-time driving on mobile devices.

Last but not least, we build a large-scale hybrid data engine and adopt a hybrid supervision strategy to support generalizable reconstruction and robust animation. The data engine combines high-quality captured 3D data with generated pseudo-4D data: the captured data provides reliable geometry and appearance anchors, while the generated data expands identity, viewpoint, expression, and appearance diversity, improving cross-identity generalization and motion robustness.

This work substantially extends our conference paper, FlexAvatar~\cite{peng2026flexavatar}. The conference version supports flexible reconstruction from $1$ to $N$ images and detailed deformation, but still requires refinement for challenging out-of-distribution identities and appearances (Fig.~\ref{fig:baseline2}), and relies on a computationally heavy dynamic decoder. FlexAvatar++ addresses these limitations with reconstruction-oriented multi-view synthesis, hybrid supervision for improved generalization, and a lightweight latent-space dynamic branch for efficient mobile animation.

To sum up, our main contributions are summarized as follows:
\begin{itemize}
\item
We present FlexAvatar++, which reconstructs high-fidelity animatable Gaussian head avatars from casually captured single portraits without per-subject optimization, and supports real-time animation on mobile devices and strong generalization to unseen individuals.

\item
We introduce RMS, a reconstruction-oriented multi-view synthesizer that converts a single portrait image into camera-controlled and 3D-consistent views, bridging casual image acquisition and high-fidelity explicit Gaussian reconstruction.

\item
We decouple static identity reconstruction and dynamic facial motion in a shared UV latent space: a static reconstruction branch maps RMS-synthesized views into an identity-preserving latent for static Gaussian reconstruction, while a lightweight dynamic branch uses position maps as dense geometric guidance to predict expression-dependent latent residuals for mobile real-time driving.

\item
We build a large-scale hybrid data engine that combines captured 3D data with generated pseudo-4D data under hybrid supervision, providing reliable 3D anchors while expanding identity diversity for robust generalization.
\end{itemize}
\section{Related Work}
\label{sec:related_works}

\begin{figure*}[t]
\vspace{-2pt}
    \centering
    \includegraphics[width=\linewidth]{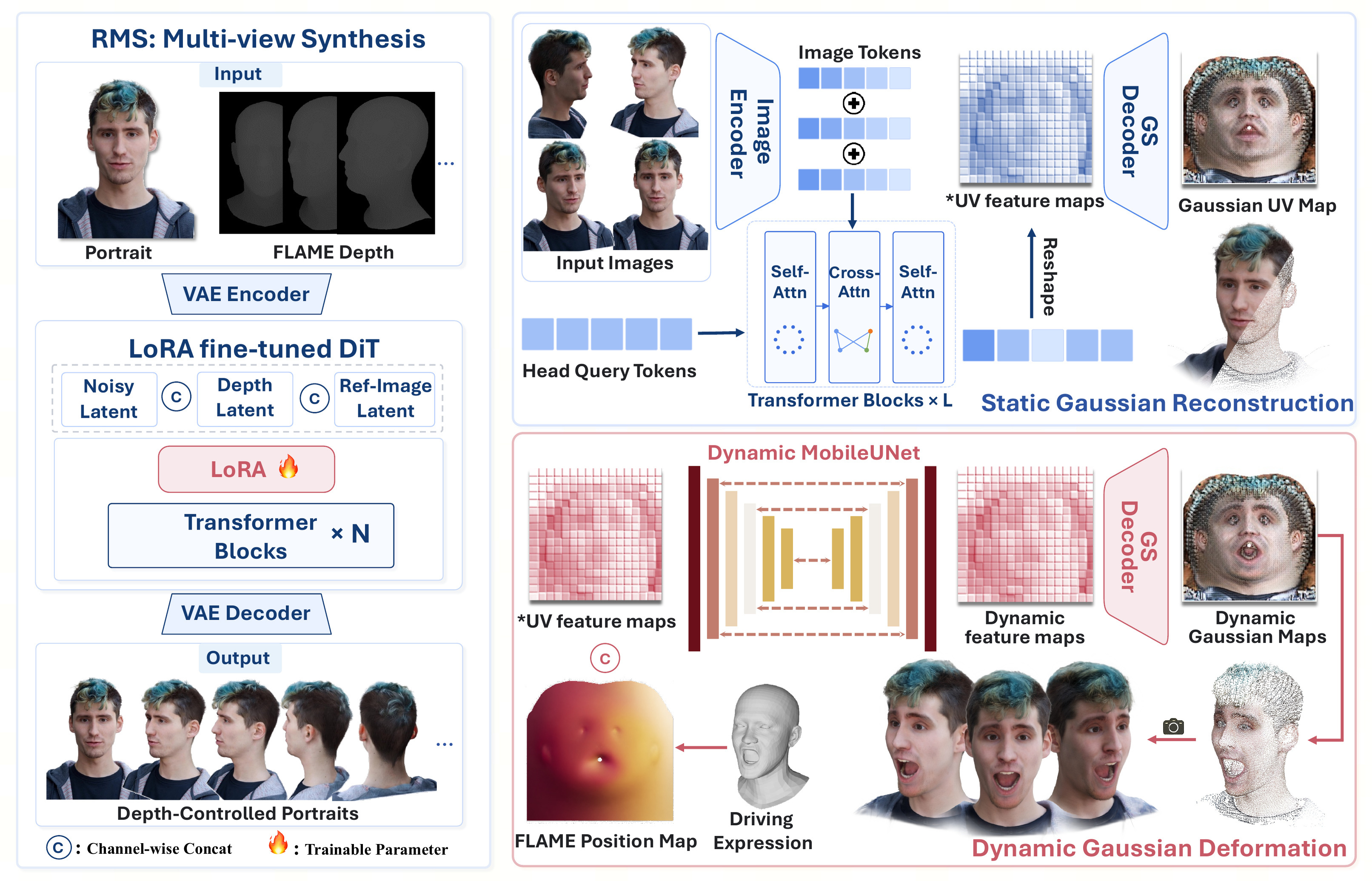}
    \vspace{-2mm}
    \caption{\textbf{Overview of FlexAvatar++.} RMS transforms a single portrait into same-expression multi-view observations under controlled cameras. Their known camera parameters are used internally for reconstruction, requiring no camera annotations from the user. A feed-forward reconstruction backbone aggregates the input views into a UV-aligned latent representation, which a shared decoder maps to static Gaussian attributes. For animation, MobileUNet takes a neutral-expression reference latent together with FLAME-derived UV position-map and pose conditions, and predicts an expression-dependent latent residual. The updated latent is decoded into dynamic Gaussian attributes by the same decoder, and the resulting Gaussians are rendered directly under the target camera.
    }
    \label{fig:overview}
    \vspace{-4mm}
\end{figure*}

\subsection{3D-aware Portrait Animation}
Research on 3D-aware portrait animation has developed in two main directions, both aiming to improve the controllability and visual quality of animatable portrait generation.
The first track synthesizes portraits in image space under 3D control signals, for example with personalized diffusion models~\cite{taubner2024cap4d,taubner2025mvp4d,zhao2025x}. These methods produce convincing frontal results, but because the final images are rendered by 2D screen-space networks, they trade strict 3D consistency for image quality. 
The second track models the face with explicit 3D representations, such as 3D volumes~\cite{drobyshev2022megaportraits}, neural pipelines~\cite{tewari2020stylerig}, meshes~\cite{khakhulin2022rome}, TriPlane structures~\cite{deng2024portrait4d, deng2024portrait4dv2, chu2024gpavatar, tran2024voodoo3d, tran2024voodooxp}, or 3D Gaussian primitives~\cite{chu2024gagavatar,he2025lam, ren2026omgavataroneshotmultilodgaussian}, while relying primarily on 2D supervision. Facial motion and expression in these systems are usually controlled through a 3D morphable model (3DMM)~\cite{blanz19993dmm, li2017flame}.
Although explicit 3D formulations improve geometric coherence, many existing portrait-animation pipelines are still primarily designed for reenactment under limited viewing conditions rather than for reconstructing complete, high-fidelity, freely drivable 3D head avatars from a single casual portrait.

\subsection{Personalized 3D Avatar Reconstruction}
Person-specific methods reconstruct high-quality drivable avatars from multi-view captures \cite{qian2024gaussianavatars,xu2023gaussianheadavatar,zielonka2023insta,zielonka2023d3ga,jiang2025reperformer,jiang2026director, teotia2024gaussianheads} or monocular videos \cite{xiang2024flashavatar,zheng2023pointavatar,chen2024monogaussianavatar,zheng2022imavatar,xu2023avatarmav, zhang2025logavatar, gafni2021nerface,grassal2022nha,tang2024gaf,li2025rgbavatar, HRAvatar, peng2025parametricgaussianhumanmodel}. Because each avatar is optimized for a single subject, training is time-consuming, and the resulting model largely interpolates within its training frames, which limits generalization to unseen expressions and identities. Large-scale multi-view datasets \cite{kirschstein2023nersemble, ava256, pan2023renderme, yang2020facescape,Chen_2026_CVPR, buehler2024cafca} make it possible to learn strong facial priors. Representative examples are NeRF-based parametric head models \cite{hong2022headnerf, yang2024vrmm,yu2024one2avatar}, Gaussian-based priors \cite{xu2025gphm,zheng2024headgap, guo2025segadrivable3dgaussian, wang2026intercoser, li2024uravatar, chen2026relightable, Xu_2026_CVPR}, and 3D-aware GANs trained on 2D image collections \cite{sun2023next3d,tang20233dfaceshop,lee2022expgan,bergman2022gnarf,yu2025gaia,zhao2024invertavatar,chan2021pigan,chan2022eg3d,gu2021stylenerf}. Although these priors yield high visual quality, fitting them to a new person typically still requires expensive inversion or optimization \cite{sun2022ide3d,liu20223dfmgan,yuan2023goae,bhattarai2024triplanenet}. More fundamentally, even large captured datasets contain only a few thousand distinct identities, far too few to cover real-world facial diversity. 3D GANs ease this data bottleneck by learning from 2D images, yet their quality tends to degrade under large viewpoint extrapolation.
Recent methods have also started to bridge high-fidelity avatar reconstruction with more practical feed-forward settings. We discuss these feed-forward models in the next subsection.

\subsection{Feed-forward 3D Reconstruction Models}
Generalizable feed-forward reconstruction models enable efficient 3D recovery from single or sparse images. LRM~\cite{hong2023lrm} introduces a transformer-based architecture for single-image NeRF reconstruction, while subsequent methods predict Gaussian representations for efficient novel-view synthesis~\cite{tang2024lgm,xu2024grm,zhang2024gs,charatan2024pixelsplat,chen2024mvsplat,liu2025mvsgaussian}. These methods primarily address geometry and appearance reconstruction rather than controllable facial dynamics. FaceLift~\cite{lyu2025facelift} combines multi-view diffusion with feed-forward Gaussian reconstruction to recover complete heads from single images, but primarily targets static reconstruction rather than a reusable model for real-time expression control. L4GM~\cite{ren2024l4gm} extends reconstruction to dynamic sequences, addressing video-conditioned 4D recovery rather than independently driven avatar creation.

Building on these reconstruction paradigms, recent methods extend feed-forward reconstruction to animatable head avatars through different architectural designs. Avat3r~\cite{Kirschstein2025avat3r} and Kirschstein et al.'s FlexAvatar~\cite{kirschstein2026flexavatar} employ transformer-based models for expressive avatar reconstruction and animation, but their computationally intensive driving networks pose challenges for real-time deployment on mobile devices. LAM~\cite{he2025lam} and UIKA~\cite{wu2026uika} offer efficient alternatives based on FLAME-driven deformation, yet relying on parametric deformation limits their ability to capture fine-grained expression-dependent changes beyond the FLAME model. HeadsUp~\cite{ntavelis2026large} scales Gaussian head reconstruction to more than 10,000 captured identities, but relies on multi-view observations and focuses primarily on reconstruction rather than a dedicated lightweight model for detailed facial dynamics.

Our conference version, FlexAvatar~\cite{peng2026flexavatar}, supports feed-forward reconstruction and animation of Gaussian head avatars from flexible image inputs. However, its generalization to out-of-distribution identities and appearances remains limited, sometimes requiring per-subject refinement, while its dynamic decoder incurs substantial computational overhead.

Our approach addresses these challenges by coupling reconstruction-oriented view synthesis (RMS) with a unified framework for static reconstruction and dynamic animation. RMS provides appearance-consistent multi-view observations for faithful identity reconstruction, while hybrid training on generated pseudo-4D data and captured observations broadens identity and appearance coverage. To preserve the recovered appearance during animation, the framework decouples identity reconstruction from motion modeling within a shared latent space. The motion component is handled by a lightweight driving module that captures detailed expression-dependent deformation and supports real-time animation on mobile devices.
\vspace{-6pt}
\section{Method}

\subsection{Overview}
FlexAvatar++ aims to construct a high-fidelity and animatable Gaussian head avatar from a single portrait.
As illustrated in Fig.~\ref{fig:overview}, our framework contains three main components and is trained with a large-scale hybrid data engine.
First, a reconstruction-oriented multi-view synthesizer (RMS, Sec.~\ref{sec:rms}) expands the input portrait into multi-view observations of the same facial expression under controlled cameras with known parameters, requiring no user-provided camera parameters.
Second, a static LRM (Sec.~\ref{sec:decoupled_lrm_unet}) aggregates these observations into a UV-aligned latent that encodes both identity and the observed expression, and decodes it into a corresponding static Gaussian avatar.
Third, a dynamic branch built on MobileUNet, a lightweight U-Net with a MobileNetV3-Large encoder (Sec.~\ref{sec:dynamic}), starts from a neutral-expression latent obtained through latent neutralization, and predicts expression-dependent latent residuals conditioned on FLAME-derived UV position maps and pose parameters.
The updated latent is mapped to dynamic Gaussian attributes by the shared decoder, and the resulting Gaussians are rendered directly under the target camera.
This lightweight design enables real-time avatar driving on resource-constrained edge devices such as VR headsets (e.g., PICO 4 Ultra).
Finally, the static and dynamic branches are trained with the hybrid data engine (Sec.~\ref{sec:hybrid_training}), which complements our captured FaceCap~\cite{peng2026flexavatar} data with FaceGen, a pseudo-4D dataset generated by RMS from in-the-wild portraits to broaden identity and appearance coverage.

\subsection{Reconstruction-Oriented Multi-view Synthesis}
\label{sec:rms}
Reconstructing self-occluded regions and non-frontal geometry from a single portrait solely through a learned 3D prior is inherently underconstrained.
We therefore introduce reconstruction-oriented multi-view synthesis (RMS), which adapts the pretrained Wan video generation model~\cite{wan2025wan} to convert a single portrait into 3D-consistent images of the same facial expression under controlled target camera views.
As outlined in the overview, RMS serves two complementary purposes.
At inference time, it provides controlled multi-view observations that complete the missing regions before reconstruction, allowing the subsequent LRM to focus on recovering 3D structure and appearance from richer evidence rather than jointly hallucinating unseen content.
Offline, it serves as the generative core of our data engine: by exploiting the rich prior of pretrained video generation models, RMS turns in-the-wild portraits of identities beyond our captured data into geometrically consistent multi-view imagery, which is further animated into pseudo-4D training data (Sec.~\ref{sec:hybrid_training}).

\vspace{1mm}
  \noindent\textbf{Geometry-aware 3D-consistency control.}
  Given an input portrait $I$, we first estimate its FLAME parameters and source camera parameters using an off-the-shelf monocular fitting method~\cite{giebenhain2025pixel3dmm}. The estimated source camera defines the input viewpoint for constructing the target camera trajectory.
  We then render the fitted FLAME mesh along a controlled target camera trajectory $\{\Pi_n\}_{n=1}^{M}$, keeping its shape and facial expression fixed to obtain a depth sequence $\{D_n\}_{n=1}^{M}$.
  The frozen VAE encoder $\mathcal{E}$ maps the depth sequence and the input
  portrait into their latent representations,
  $\mathbf{Z}_{D}=\mathcal{E}(\{D_n\}_{n=1}^{M})$ and
  $\mathbf{Z}_{I}=\mathcal{E}(I)$, respectively.
  We zero-pad $\mathbf{Z}_{I}$ along the temporal dimension to match the
  temporal extent of the video latent, yielding
  $\widetilde{\mathbf{Z}}_{I}$.
  At each flow-matching timestep $t$, the depth latent
  $\mathbf{Z}_{D}$ and portrait latent $\widetilde{\mathbf{Z}}_{I}$ are
  concatenated with the noisy video latent $\mathbf{Z}_{t}$ along the
  channel dimension:
  \begin{equation}
      \mathbf{X}_{t}
      =
      \operatorname{Concat}_{c}
      \left(
          \mathbf{Z}_{t},
          \mathbf{Z}_{D},
          \widetilde{\mathbf{Z}}_{I}
      \right).
  \end{equation}
  The DiT-based flow-matching model then predicts the velocity field from
  $\mathbf{X}_{t}$, whose integration produces the clean video latent
  $\widehat{\mathbf{Z}}_{0}$. The frozen VAE decoder $\mathcal{D}$ then
  maps it back to the image space,
  $\{\widehat{I}_{n}\}_{n=1}^{M}
  =\mathcal{D}(\widehat{\mathbf{Z}}_{0})$.
  Since all depth maps are rendered from the same underlying 3D geometry,
  they preserve a shared facial structure across different viewpoints and
  constrain the generated images to conform to it. This geometry-aware
  conditioning substantially reduces cross-view structural ambiguity,
  leading to multi-view portrait synthesis with improved 3D consistency.

\vspace{1mm}
\noindent\textbf{Trajectory-interpolated camera motion.}
Instead of directly generating images at $N$ sparsely sampled viewpoints, we interpolate the camera poses between the input and target viewpoints to construct a dense trajectory of $M$ frames, where $M>N$.
The resulting gradual camera motion keeps the viewpoint change between adjacent frames small and thereby more effectively activates the temporal consistency prior of the pretrained video model.
Consequently, identity, appearance, and facial structure are better preserved throughout the generated sequence, yielding more consistent target views for downstream avatar reconstruction.
We use two RMS generation configurations for different purposes. For offline pseudo-4D data generation in the data engine, where generation time is not critical, we generate a dense 97-frame sequence, comprising 17 transition frames followed by 80 frames along a horizontal orbit around the head. For avatar creation at inference time, we use a shorter 13-frame sequence comprising 5 transition frames and 8 orbital frames to balance quality and efficiency: it substantially reduces the number of frames generated before reconstruction while still providing multi-view observations adequate for reconstruction.
In both configurations, the facial expression is held fixed. The synthesized images provide multi-view observations for the static reconstruction module together with their known camera parameters.

\vspace{1mm}
\noindent\textbf{Training data and model adaptation.}
To train RMS, we construct a paired dataset comprising 2,000 training identities, with 20 expressions per identity.
For each identity-expression pair, we first reconstruct the subject from the captured multi-view observations and then re-render the reconstruction along the interpolated camera trajectory to obtain RGB supervision at each viewpoint.
We render the corresponding FLAME depth maps under the same cameras, yielding frame-aligned depth--RGB pairs while keeping the expression fixed throughout each sequence.
This data construction covers diverse identities and expressions and provides supervision at interpolated viewpoints beyond the original capture cameras.
Starting from the pretrained Wan model, we perform parameter-efficient LoRA~\cite{hu2021lora} fine-tuning on these paired sequences, adapting its video prior to depth-controlled human-head view synthesis while retaining the temporal consistency learned during large-scale video pretraining.

\subsection{Feed-Forward Static Gaussian Reconstruction}
\label{sec:decoupled_lrm_unet}
Given the multi-view images synthesized by RMS, depicting the same subject under the same facial expression, our feed-forward reconstruction module directly reconstructs a static Gaussian head in a single forward pass.
These images provide complementary observations of the subject's geometry and appearance under the known cameras used for synthesis.
The module aggregates these multi-view observations into a fixed-resolution UV-aligned latent representation and decodes it into Gaussian attributes.
Following our conference version~\cite{peng2026flexavatar}, the module is agnostic to the number of input views: it accepts a variable-length set of $N$ views ($N\in\{1,\ldots,10\}$ during training), so a single model can reconstruct from different numbers of synthesized views without retraining.
Consequently, it reconstructs the subject's identity and observed expression without requiring per-subject optimization.

\vspace{1mm}
\noindent\textbf{Static LRM for expression-preserving Gaussian reconstruction.}
Denoting the $N$ synthesized views by $\{I_i\}_{i=1}^{N}$ and their known camera parameters by $\{K_i,E_i\}_{i=1}^{N}$, we encode each image together with its camera representation:
\begin{equation}
f_i=E_{\mathrm{img}}\!\left(
I_i,E_{\mathrm{cam}}(K_i,E_i)
\right),\quad i\in\{1,\ldots,N\},
\end{equation}
where $E_{\mathrm{cam}}$ represents camera rays using Pl\"ucker coordinates, $E_{\mathrm{img}}$ denotes the image encoder, and $f_i\in\mathbb{R}^{L_i\times D}$ denotes the resulting image-camera tokens.
The image encoder first embeds the RGB image into patch features, concatenates them with the camera-ray features, and processes the combined features with convolutional layers to produce compact visual tokens.
All view tokens are concatenated along the token dimension into a variable-length sequence:
\begin{equation}
F_{\mathrm{img}}=\operatorname{Concat}_{\mathrm{token}}
\left(f_1,\ldots,f_N\right)
\in\mathbb{R}^{(\sum_{i=1}^{N}L_i)\times D}.
\end{equation}

\vspace{1mm}
\noindent\textbf{Head Query for flexible UV-aligned aggregation.}
We introduce structured, learnable Head Query tokens $Q_{\mathrm{H}}\in\mathbb{R}^{N_H\times D}$ as spatial anchors in canonical UV space.
At each forward pass, we add a two-dimensional positional encoding to the learnable Head Query tokens and then iteratively update the resulting features through transformer blocks conditioned on the variable-length image tokens:
\begin{equation}
\begin{aligned}
Q_{\mathrm{H}}^{0} &= Q_{\mathrm{H}}+\operatorname{PE}(U),\\
Q_{\mathrm{H}}^{l} &= \operatorname{TransBlock}_{l}
\left(Q_{\mathrm{H}}^{l-1},F_{\mathrm{img}}\right),\quad l=1,\ldots,L,\\
F_{\mathrm{Q}} &= Q_{\mathrm{H}}^{L}.
\end{aligned}
\end{equation}
Here, $U\in\mathbb{R}^{N_H\times 2}$ contains the canonical UV coordinates of the Head Query tokens and $\operatorname{PE}(U)$ denotes their two-dimensional positional encoding.
Within each $\operatorname{TransBlock}_l$, the current Head Query tokens $Q_{\mathrm{H}}^{l-1}$ serve as the queries, while the image-token sequence $F_{\mathrm{img}}$ provides the keys and values for cross-attention.
Each block also uses self-attention to exchange information among the Head Query tokens and a feed-forward network to refine their features.
Cross-attention thus transforms arbitrary-length multi-view observations into a fixed-dimensional head representation $F_{\mathrm{Q}}\in\mathbb{R}^{N_H\times D}$ that retains both the subject identity and the expression present in the inputs.
We reshape it into a source-expression feature map in UV space:
\begin{equation}
F_{\mathrm{src}}=\operatorname{Reshape}(F_{\mathrm{Q}})
\in\mathbb{R}^{H\times W\times D},\qquad N_H=H\cdot W.
\end{equation}
Here, $F_{\mathrm{src}}$ denotes the UV-aligned latent representation of the source subject, encoding both the identity and the facial expression observed in the input views.
The shared UV indexing links the implicit query representation to spatial head geometry, but does not remove the observed expression from the feature.
The UV-space Gaussian decoder $D_{\mathrm{uv}}$, shared by the static and dynamic branches, maps the source-expression feature map to per-texel Gaussian attributes, with position offsets added to the canonical FLAME position map $P_{\mathrm{uv}}$:
\begin{equation}
\small
\begin{gathered}
(\Delta P_{\mathrm{st}},S_{\mathrm{st}},R_{\mathrm{st}},\alpha_{\mathrm{st}},C_{\mathrm{st}})=D_{\mathrm{uv}}(F_{\mathrm{src}}),\\
G_{\mathrm{src}}=\bigl\{P_{\mathrm{uv}}+\Delta P_{\mathrm{st}},S_{\mathrm{st}},R_{\mathrm{st}},\alpha_{\mathrm{st}},C_{\mathrm{st}}\bigr\}\big|_{M_{\mathrm{uv}}=1}\,,
\end{gathered}
\end{equation}
where $S_{\mathrm{st}}$, $R_{\mathrm{st}}$, and $\alpha_{\mathrm{st}}$ denote Gaussian scales, rotations, and opacities, respectively; $M_{\mathrm{uv}}$ removes invalid UV texels, and $C_{\mathrm{st}}$ denotes the first-order spherical harmonics (SH) coefficients for Gaussian color.
Therefore, $G_{\mathrm{src}}$ reconstructs the same expression observed in the input images, rather than a neutral or expression-invariant avatar.

\vspace{1mm}
\noindent\textbf{Static training objective.}
For the static LRM branch, we use image-level reconstruction losses with geometric regularization.
The rendered static avatar is supervised with photometric and perceptual losses~\cite{zhang2018lpips}:
\begin{equation}
\begin{aligned}
\mathcal{L}^{\mathrm{st}}_{l1} & =\left\|I_{\mathrm{st}}-I_{\mathrm{gt}}\right\|_1, \\
\mathcal{L}^{\mathrm{st}}_{ssim} & =1-\operatorname{SSIM}\left(I_{\mathrm{st}}, I_{\mathrm{gt}}\right),\\
\mathcal{L}^{\mathrm{st}}_{lpips}& =\operatorname{LPIPS}\left(I_{\mathrm{st}}, I_{\mathrm{gt}}\right).
\end{aligned}
\end{equation}
To preserve fine-grained oral details, we additionally apply an LPIPS loss on the mouth region:
\begin{equation}
\mathcal{L}^{\mathrm{st}}_{m\mbox{-}lpips} = \operatorname{LPIPS}(I_{\mathrm{st}} \odot M_{\mathrm{mouth}}, I_{\mathrm{gt}} \odot M_{\mathrm{mouth}}).
\end{equation}
Here, $M_{\mathrm{mouth}}$ is a mouth-region mask obtained using an off-the-shelf face-parsing method.
We regularize Gaussian position offsets relative to the canonical FLAME position map $P_{\mathrm{uv}}$ and penalize Gaussian scales to discourage excessive displacement and size:
\begin{equation}
\mathcal{L}^{\mathrm{st}}_{xyz} = \|\Delta P_{\mathrm{st}}\|_2^2, \quad
\mathcal{L}^{\mathrm{st}}_{scale} = \|S_{\mathrm{st}}\|_2^2.
\end{equation}
Both terms are evaluated only at valid UV texels where $M_{\mathrm{uv}}=1$.
The static objective is
\begin{equation}
\begin{aligned}
\mathcal{L}_{\mathrm{st}} &= \lambda_{l1} \mathcal{L}^{\mathrm{st}}_{l1}+\lambda_{ssim} \mathcal{L}^{\mathrm{st}}_{ssim}+\lambda_{lpips} \mathcal{L}^{\mathrm{st}}_{lpips} \\
&+ \lambda_{mouth} \mathcal{L}^{\mathrm{st}}_{m\mbox{-}lpips} + \lambda_{xyz} \mathcal{L}^{\mathrm{st}}_{xyz} + \lambda_{scale} \mathcal{L}^{\mathrm{st}}_{scale}.
\end{aligned}
\label{eqn:loss}
\end{equation}

\subsection{Real-Time Driving with Detailed Deformation}
\label{sec:dynamic}
Given the reconstructed avatar, the dynamic branch animates it under target FLAME expressions and poses in real time.
Instead of re-running the reconstruction model for every driving frame, it operates in the same UV-aligned latent space and reuses the shared Gaussian decoder of the static branch.
Starting from a neutral-expression reference latent, a lightweight MobileUNet driver predicts an expression-dependent latent residual conditioned on FLAME-derived UV position maps and pose parameters, and the updated latent is decoded into dynamic Gaussians for direct rendering.
Consequently, each driving frame requires only a lightweight latent update and Gaussian decoding, enabling real-time animation on mobile devices.

\vspace{1mm}
\noindent\textbf{Position-map-driven dynamic latent decoding.}
\label{Decoding}
The dynamic branch uses a neutral-expression latent as the animation reference.
We denote the complete multi-view encoder described above, comprising the image encoder $E_{\mathrm{img}}$ and Head Query aggregation, as $E_{\mathrm{mv}}$.
Since the source portrait may exhibit an arbitrary expression, we map every reconstructed source latent $F_{\mathrm{src}}$ to a neutral-expression latent using an auxiliary expression-neutralization module $\mathcal{N}$, yielding $F_{\mathrm{neu}}=\mathcal{N}(F_{\mathrm{src}})$.
We train this module using the already-trained reconstruction model to construct multiple source-expression/neutral latent pairs for each training identity, where the target is encoded from multi-view images $\{I_i^{\mathrm{neu}}\}_{i=1}^{N}$ of the same identity under a neutral expression:
\begin{equation}
F_{\mathrm{neu}}^{\star}=E_{\mathrm{mv}}\!\left(
\{I_i^{\mathrm{neu}},K_i,E_i\}_{i=1}^{N}\right).
\end{equation}
The module is also trained to leave already-neutral latents unchanged, so that neutral and expressive portraits are handled by the same pipeline without an explicit neutrality test.
The resulting neutralized latent is then used as the reference for the dynamic branch described below.

To capture localized expression deformations, we use the UV position map of a driven FLAME~\cite{li2017flame} template as the motion signal.
Given expression parameters $\boldsymbol{\beta}$, we deform the template while keeping pose fixed at its canonical value and sample its vertex positions into UV space through barycentric interpolation.
Subtracting the canonical position map yields a differential UV position map, which serves as the geometry-only driving signal:
\begin{equation}
P_{\mathrm{drv}}=P_{\mathrm{uv}}^{\mathrm{FLAME}}(\boldsymbol{\beta})-
P_{\mathrm{uv}}^{\mathrm{FLAME}}(\boldsymbol{0}).
\end{equation}
The driving map shares the UV parameterization of the reference latent, providing spatially corresponding deformation cues.
Pose is provided separately through a 12-dimensional vector $\mathbf{p}$ that concatenates the FLAME neck pose (3), jaw pose (3), and left and right eye poses (3 each). We spatially broadcast this vector to form the pose map $P_{\mathrm{pose}}$.
We use lightweight input and output modules to adapt the latent dimensions, allowing MobileUNet to perform multi-scale processing at a higher spatial resolution:
\begin{equation}
\begin{aligned}
\widetilde{F}_{\mathrm{UV}}&=\mathcal{U}(F_{\mathrm{neu}})\oplus P_{\mathrm{drv}}\oplus P_{\mathrm{pose}},\\
\Delta F_{\mathrm{drv}}&=\mathcal{P}\!\left(\operatorname{MobileUNet}(\widetilde{F}_{\mathrm{UV}})\right),\\
F_{\mathrm{dyn}}&=F_{\mathrm{neu}}+\Delta F_{\mathrm{drv}}.
\end{aligned}
\end{equation}
Here, $\mathcal{U}$ upsamples the reference latent to $256\times256$, while $\mathcal{P}$ downsamples and projects the network output back to $64\times64\times512$ for residual addition. The operator $\oplus$ denotes channel-wise concatenation.
Finally, the dynamic latent is passed through the same decoder as the static branch to obtain the dynamic UV Gaussian map, whose valid texels define the Gaussians rendered directly under the target camera:
\begin{equation}
\small
\begin{gathered}
(\Delta P_{\mathrm{dyn}},S_{\mathrm{dyn}},R_{\mathrm{dyn}},\alpha_{\mathrm{dyn}},C_{\mathrm{dyn}})
=D_{\mathrm{uv}}(F_{\mathrm{dyn}}),\\
\begin{aligned}
G_{\mathrm{dyn}}=\bigl\{&P_{\mathrm{uv}}+\Delta P_{\mathrm{dyn}},S_{\mathrm{dyn}},\\
&R_{\mathrm{dyn}},\alpha_{\mathrm{dyn}},C_{\mathrm{dyn}}\bigr\}\big|_{M_{\mathrm{uv}}=1}\,,
\end{aligned}\\
I_{\mathrm{dyn}}=\mathcal{R}\!\left(G_{\mathrm{dyn}},\Theta\right).
\end{gathered}
\end{equation}
where $\mathcal{R}(\cdot,\Theta)$ is the differentiable Gaussian renderer and $\Theta$ denotes the target camera parameters.
The neutral-reference latent $F_{\mathrm{neu}}$ and its upsampled features $\mathcal{U}(F_{\mathrm{neu}})$ are computed once during avatar creation and cached for subsequent animation.
Each driving frame requires latent-residual prediction, Gaussian decoding of the updated latent, and rendering; the one-time latent upsampling is excluded from our per-frame cost analysis.

\vspace{1mm}
\noindent\textbf{MobileUNet for lightweight real-time driving.}
We use a lightweight MobileUNet as the dynamic driver. Like a conventional U-Net~\cite{ronneberger2015u}, MobileUNet follows an hourglass architecture comprising a downsampling encoder and an upsampling decoder. 
The downsampling encoder adopts a MobileNetV3-Large backbone~\cite{howard2019mobilenetv3}, 
while the upsampling decoder uses lightweight convolutional blocks and skip connections to preserve multi-scale feature fusion while reducing computational cost.

\vspace{1mm}
\noindent\textbf{Dynamic training objective.}
During dynamic training, we freeze both the pretrained static reconstruction encoder $E_{\mathrm{mv}}$ and the shared Gaussian decoder $D_{\mathrm{uv}}$, and train the dynamic branch, including MobileUNet and the input and output adaptation modules $\mathcal{U}$ and $\mathcal{P}$.
To directly supervise expression-dependent deformations in latent space, we introduce a latent-level loss.
Specifically, we encode the ground-truth multi-view images of the same identity under the target driving condition using the frozen static reconstruction encoder to obtain the target latent:
\begin{equation}
F_{\mathrm{dyn}}^{\star}=E_{\mathrm{mv}}\!\left(
\{I_i^{\mathrm{gt}},K_i,E_i\}_{i=1}^{N}\right).
\end{equation}
We then directly constrain the predicted dynamic latent $F_{\mathrm{dyn}}$ with this reference:
\begin{equation}
\mathcal{L}^{\mathrm{dyn}}_{\mathrm{latent}} = \left\|F_{\mathrm{dyn}}-F_{\mathrm{dyn}}^{\star}\right\|_1.
\end{equation}
The dynamic branch uses the same photometric, perceptual, and mouth-region losses as the static branch, with the superscript $\mathrm{st}$ replaced by $\mathrm{dyn}$ and all terms evaluated on the dynamic output.
The total dynamic objective is
\begin{equation}
\begin{aligned}
\mathcal{L}_{\mathrm{dyn}}
&=\lambda_{l1}^{\mathrm{dyn}}\mathcal{L}^{\mathrm{dyn}}_{l1}
+\lambda_{ssim}^{\mathrm{dyn}}\mathcal{L}^{\mathrm{dyn}}_{ssim}
+\lambda_{lpips}^{\mathrm{dyn}}\mathcal{L}^{\mathrm{dyn}}_{lpips}\\
&+\lambda_{mouth}^{\mathrm{dyn}}\mathcal{L}^{\mathrm{dyn}}_{m\mbox{-}lpips}
+\lambda_{\mathrm{latent}}^{\mathrm{dyn}}\mathcal{L}^{\mathrm{dyn}}_{\mathrm{latent}}.
\end{aligned}
\end{equation}

\subsection{Hybrid Supervision with a Large-Scale Data Engine}

\label{sec:hybrid_training}
High-quality captured data provides reliable supervision but has limited coverage of diverse appearances, such as eyeglasses, accessories, distinctive hairstyles, and beards.
Generated data can expand this coverage, although it may contain artifacts or over-smoothed details.
Our data engine therefore pairs the captured FaceCap~\cite{peng2026flexavatar} data with a generated pseudo-4D dataset, FaceGen, built upon RMS, and combines the two through hybrid training.

\vspace{1mm}
\noindent\textbf{Pseudo-4D data generation.}
We first construct multi-view driving sequences from FaceCap: each selected recording is reconstructed as a Gaussian head avatar and re-rendered at a fixed set of target viewpoints, so that frames at the same timestamp capture the same facial motion from different viewpoints.
Given a single in-the-wild portrait of a new identity, RMS uses the dense 97-frame configuration to synthesize source images, from which we take the frames at the same target viewpoints, keeping the source expression consistent across views.
We then use a portrait-animation method~\cite{guo2024liveportrait} to animate each synthesized portrait with the driving sequence rendered from the same viewpoint, preserving temporal alignment across views.
The shared driving sequences provide consistent multi-view motion guidance, while viewpoint-matched driving promotes spatial and temporal consistency in the generated sequences.
The resulting multi-view sequences serve as pseudo-4D supervision.
Repeating this process yields the FaceGen dataset of approximately 10,000 identities covering diverse accessories, hairstyles, and facial appearances.

\vspace{1mm}
\noindent\textbf{Hybrid training strategy.}
To combine the broad appearance coverage of pseudo-4D data with the reliable supervision of captured data, we apply a two-stage training schedule separately to the static reconstruction branch and the dynamic driving branch.
For each branch, we first train on a mixture of FaceGen pseudo-4D data and high-quality FaceCap data, establishing broad identity coverage while anchoring learning with reliable supervision.
We then fine-tune that branch on FaceCap alone, placing additional emphasis on the mouth-region loss to improve the reconstruction of teeth, lips, and other fine-grained oral details.
We complete both stages for the static reconstruction branch before training the dynamic branch. Throughout both stages of dynamic training, the static reconstruction encoder and shared Gaussian decoder remain frozen.
\section{Experiment}

\begin{figure*}[p]
\centering
\includegraphics[width=\textwidth]{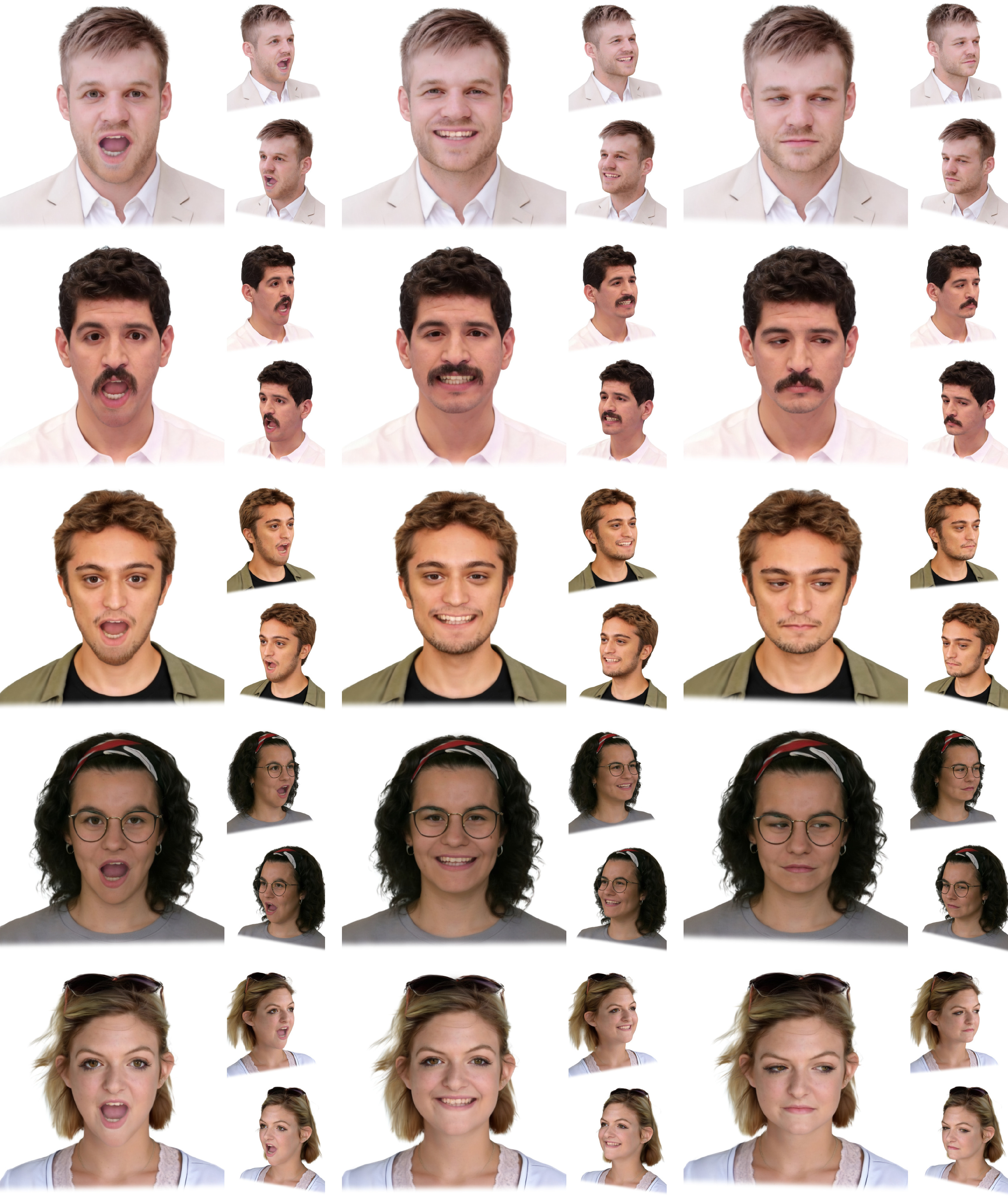}
\caption{\textbf{Gallery of animated avatars.} From a single in-the-wild portrait, FlexAvatar++ reconstructs an animatable 3D Gaussian head avatar in a feed-forward manner, drivable in real time through FLAME-derived position maps and pose parameters. Each row shows one identity, and the columns show open-mouth, smiling, and gaze expressions; all avatars in a column are driven by the same frame of a captured sequence. In each example, the large image is the frontal view and the two small images are side views. The avatars preserve individual facial features and hairstyles, reproduce expression-dependent details such as teeth, wrinkles, and eye movements, and stay 3D consistent. Please zoom in for details.}
\label{fig:animation_gallery}
\end{figure*}

\begin{figure*}[!t]
    \centering
    \includegraphics[width=\linewidth]{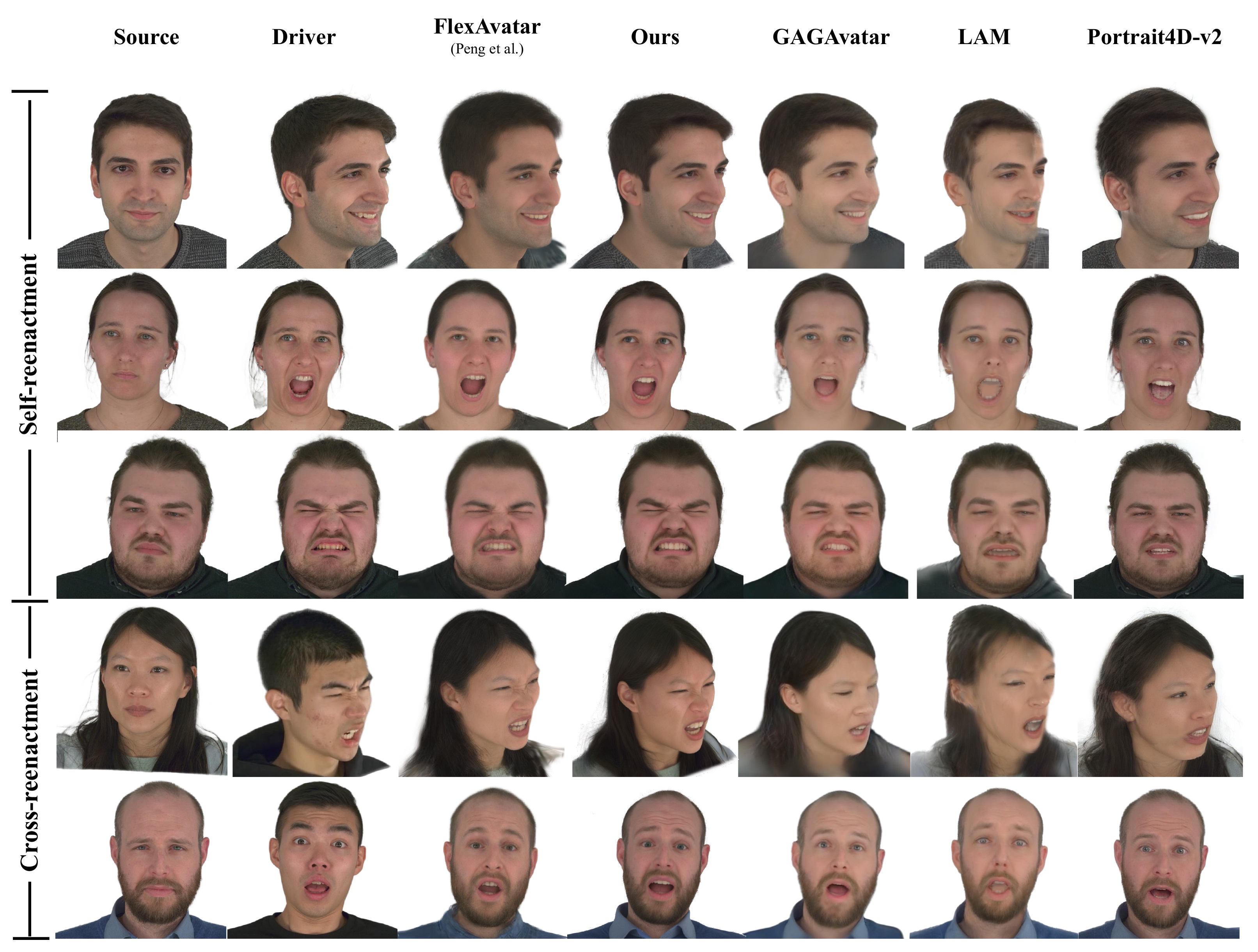}
    \vspace{-2mm}
    \caption{
        \textbf{Qualitative comparisons with baseline methods.} On the NeRSemble test set, our single-image avatar creation results show better 3D consistency and animation quality than the baselines, with clearer expression details such as wrinkles and teeth. Zoom in for details.
    }
    \label{fig:baseline1}

    \vspace{4mm}

    \begin{minipage}{\textwidth}
        \centering
        \setlength{\tabcolsep}{4pt}
        \renewcommand{\arraystretch}{1.0}

        \resizebox{0.96\linewidth}{!}{%
        \begin{tabular}{c|ccccccc|ccc}
        \hline
        \multirow{2}{*}{\footnotesize Method}
        & \multicolumn{7}{c|}{Self-Reenactment}
        & \multicolumn{3}{c}{Cross-Reenactment} \\
        \cline{2-11}
        & PSNR $\uparrow$
        & SSIM $\uparrow$
        & LPIPS $\downarrow$
        & CSIM $\uparrow$
        & AKD $\downarrow$
        & AED $\downarrow$
        & APD $\downarrow$
        & CSIM $\uparrow$
        & AED $\downarrow$
        & APD $\downarrow$ \\
        \hline

        \rule[-3.5pt]{0pt}{13pt}{\footnotesize GAGAvatar}
        & 17.4843 & 0.8409 & 0.2412 & 0.6860 & 5.4535 & 0.0790 & 0.0920 & 0.6565 & 0.1131 & 0.1106 \\

        \rule[-3.5pt]{0pt}{13pt}{\footnotesize LAM}
        & 16.5300 & 0.8257 & 0.2455 & 0.4989 & 8.8011 & 0.0940 & 0.1008 & 0.4682 & 0.1253 & 0.1222 \\

        \rule[-3.5pt]{0pt}{13pt}{\footnotesize Portrait4D-v2}
        & 18.3246 & 0.8386 & 0.1866 & 0.6395 & 6.7365 & 0.0719 & 0.0787 & 0.6129 & 0.1131 & 0.0921 \\

        \rule[-3.5pt]{0pt}{13pt}\(\vcenter{\hbox{\shortstack{\fontsize{7}{7.5}\selectfont FlexAvatar\\[-1pt]\fontsize{6}{6.5}\selectfont (Peng et al.)}}}\)
        & 19.7217 & 0.8490 & 0.1805 & 0.6369 & 5.8171 & 0.0717 & 0.0719 & 0.6086 & 0.1097 & 0.0916 \\
        \hline

        \rule[-3.5pt]{0pt}{13pt}{\footnotesize Ours}
        & \textbf{21.9240} & \textbf{0.8807} & \textbf{0.1313} & \textbf{0.8152} & \textbf{4.2749} & \textbf{0.0566} & \textbf{0.0533} & \textbf{0.7436} & \textbf{0.1092} & \textbf{0.0914} \\
        \hline
        \end{tabular}%
        }

        \captionof{table}{
            \textbf{Quantitative comparisons on the NeRSemble
            benchmark.}
            Our method achieves the best results across all reported metrics for both self- and cross-identity reenactment.
        }
        \label{tab:nersemble}
    \end{minipage}

\end{figure*}

\begin{figure*}[!t]
    \centering

    \includegraphics[width=0.94\linewidth]{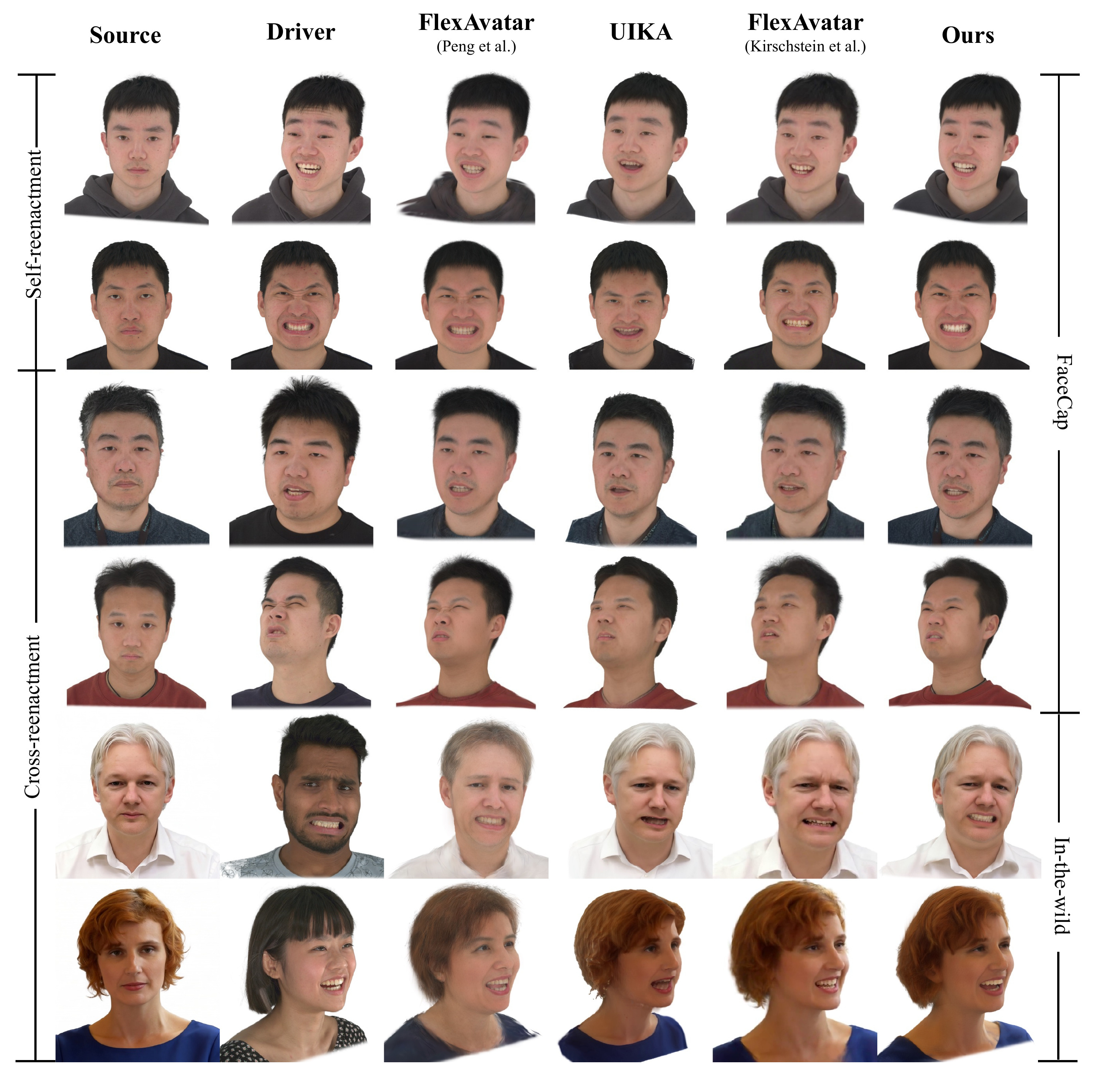}
    \vspace{-2mm}
    \caption{
        \textbf{Qualitative comparisons with recent baseline methods.}
        Our single-image avatar creation results outperform recent baselines on the FaceCap test set and on in-the-wild portraits in terms of 3D consistency, animation quality, and identity similarity. Please zoom in to see the details.
    }
    \label{fig:baseline2}

    \vspace{2mm}

    \begin{minipage}{\textwidth}
        \centering
        \setlength{\tabcolsep}{4pt}
        \renewcommand{\arraystretch}{1.0}

        \resizebox{0.96\linewidth}{!}{%
        \begin{tabular}{c|ccccccc|ccc}
        \hline
        \multirow{2}{*}{Method}
        & \multicolumn{7}{c|}{Self-Reenactment}
        & \multicolumn{3}{c}{Cross-Reenactment} \\
        \cline{2-11}
        & PSNR $\uparrow$
        & SSIM $\uparrow$
        & LPIPS $\downarrow$
        & CSIM $\uparrow$
        & AKD $\downarrow$
        & AED $\downarrow$
        & APD $\downarrow$
        & CSIM $\uparrow$
        & AED $\downarrow$
        & APD $\downarrow$ \\
        \hline

        \rule[-3.5pt]{0pt}{13pt}\(\vcenter{\hbox{\shortstack{\fontsize{7}{7.5}\selectfont FlexAvatar\\[-1pt]\fontsize{6}{6.5}\selectfont (Kirschstein et al.)}}}\)
        & 19.6146 & 0.8442 & 0.1919 & 0.7417
        & 5.9109 & 0.0698 & 0.0637
        & 0.6342 & 0.1214 & 0.0651 \\

        \rule[-3.5pt]{0pt}{13pt}UIKA
        & 17.5890 & 0.8316 & 0.2232 & 0.6459
        & 8.0435 & 0.0842 & 0.0769
        & 0.5574 & 0.0893 & 0.0625 \\

        \rule[-3.5pt]{0pt}{13pt}\(\vcenter{\hbox{\shortstack{\fontsize{7}{7.5}\selectfont FlexAvatar\\[-1pt]\fontsize{6}{6.5}\selectfont (Peng et al.)}}}\)
        & 21.2258 & 0.8577 & 0.1516 & 0.6998
        & 4.1799 & 0.0665 & 0.0557
        & 0.5556 & 0.0865 & 0.0653 \\
        \hline

        \rule[-3.5pt]{0pt}{13pt}Ours
        & \textbf{22.2632}
        & \textbf{0.8672}
        & \textbf{0.1251}
        & \textbf{0.8605}
        & \textbf{4.1421}
        & \textbf{0.0571}
        & \textbf{0.0538}
        & \textbf{0.6764}
        & \textbf{0.0845}
        & \textbf{0.0606} \\
        \hline
        \end{tabular}%
        }

        \captionof{table}{
            \textbf{Quantitative comparisons on the FaceCap
            benchmark.}
            We compare our method with three recent baselines: FlexAvatar (Kirschstein et al.), UIKA, and FlexAvatar (Peng et al.). Our method consistently outperforms these baselines in visual quality, identity similarity, and driving consistency.
        }
        \label{tab:facecap}
    \end{minipage}

\end{figure*}

\begin{figure}[t]
        \centering
        \includegraphics[width=0.92\linewidth]{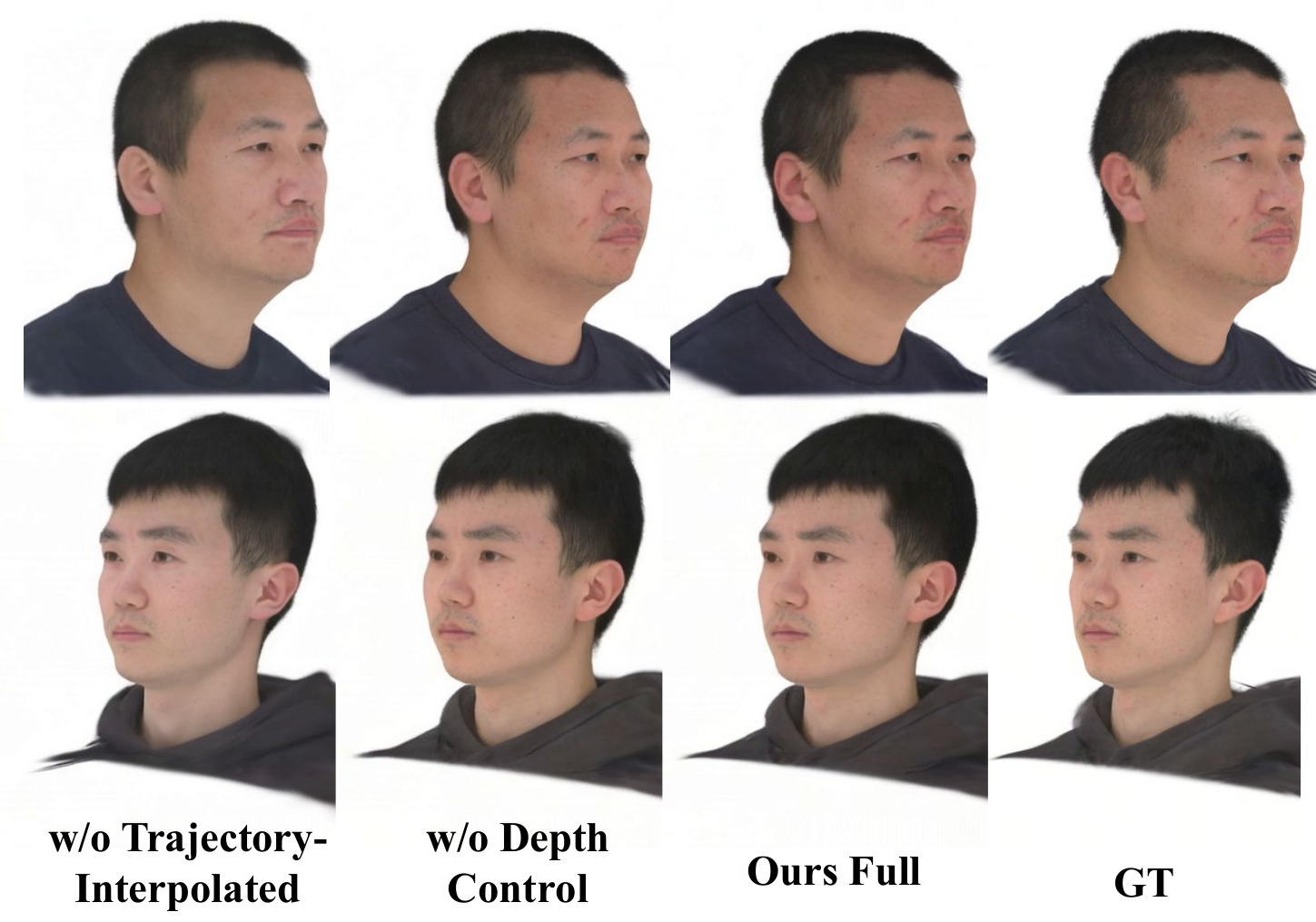}
        \vspace{-3mm}
        \caption{\textbf{Qualitative ablation of RMS.} Comparisons without trajectory interpolation or FLAME depth control, alongside the full model and ground truth.}
        \label{fig:ablationmvs}
        \par\vspace{3mm}
        \begin{minipage}{\linewidth}
        \centering
        \small
        \captionsetup{type=table}
        \begin{tabular}{lccc}
            \toprule
            Method & PSNR $\uparrow$ & LPIPS  $\downarrow$ & SSIM $\uparrow$ \\
            \midrule
            w/o Trajectory Interpolation  & 20.89 & 0.2861 & 0.9112 \\
            w/o Depth Control & 23.06 & 0.1975 & 0.9184 \\
            Ours Full & \textbf{23.99} &\textbf{ 0.1883}& \textbf{0.9319} \\
            \hline
        \end{tabular}
        \vspace{-2mm}
        \caption{\textbf{Quantitative ablation of RMS.} Metrics are computed on RMS-generated images (97-frame configuration) against reference renderings of FaceCap test identities, rather than on reconstructed avatars.}
        \label{tab:performancewan}
        \end{minipage}
        \vspace{-6mm}
\end{figure}

\begin{figure*}[t]
    \centering
    \begin{subfigure}{0.58\textwidth}
        \centering
        \includegraphics[width=\textwidth]{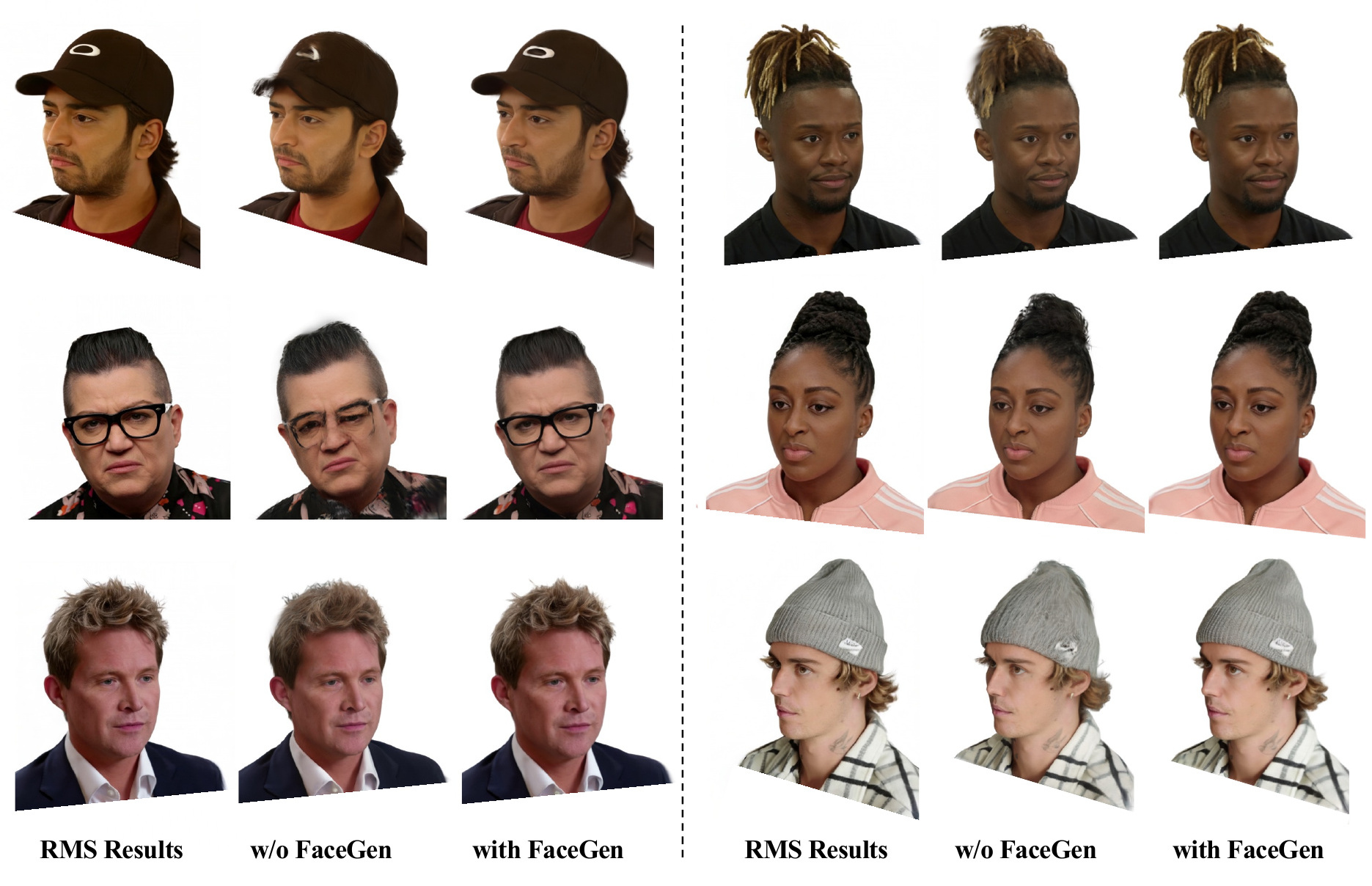}
        \caption{Reconstruction comparison with and without FaceGen training data.}
        \label{fig:facegen-vis}
    \end{subfigure}
    \begin{subfigure}{0.40\textwidth}
        \centering
        \includegraphics[width=\textwidth]{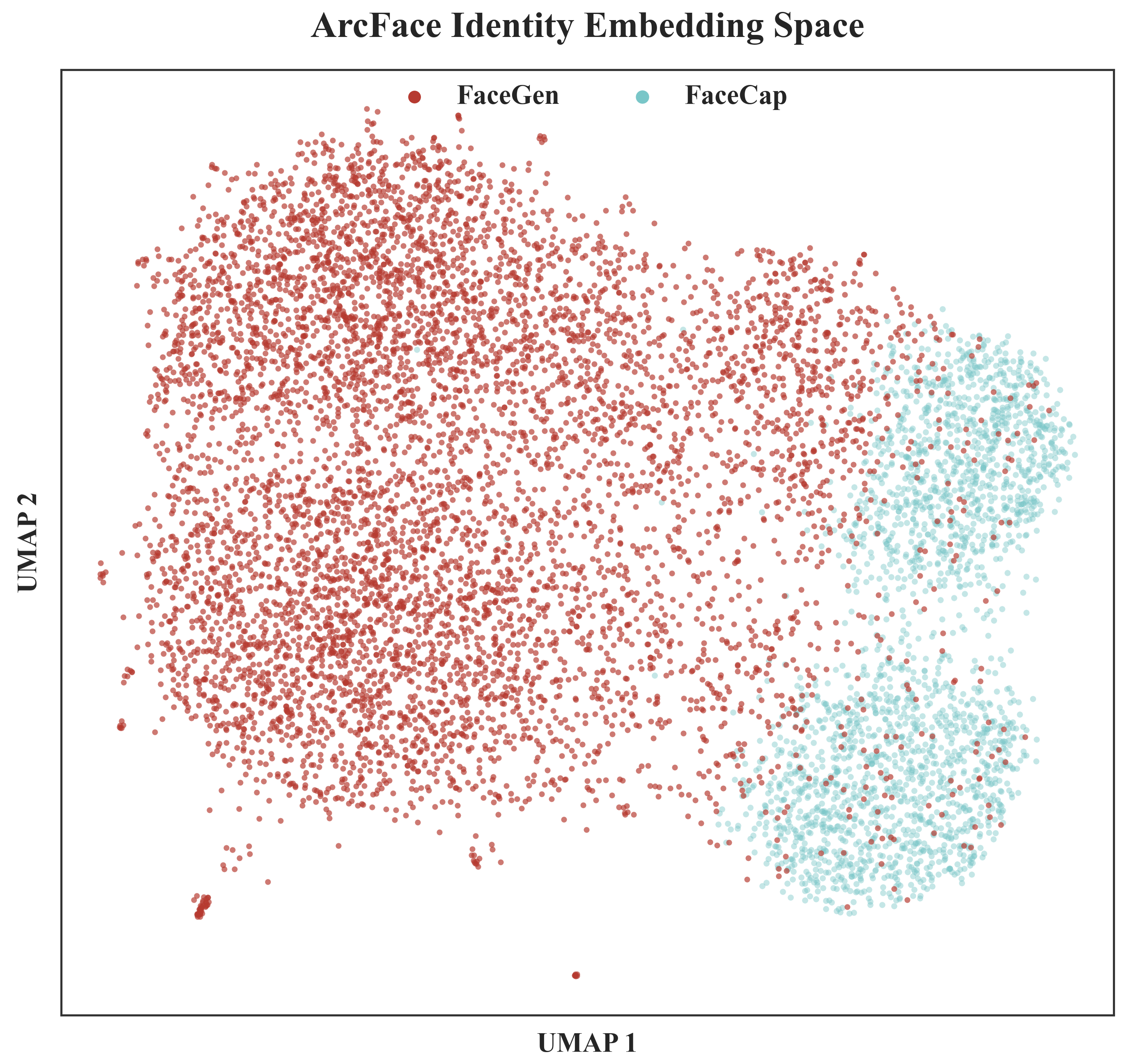}
        \caption{UMAP visualization of ArcFace identity features from FaceGen and FaceCap.}
        \label{fig:umap}
    \end{subfigure}
    \caption{\textbf{Evaluation of FaceGen data.} (a) Training with FaceGen improves generalization to unseen identities, particularly those with complex headwear and eyeglasses. (b) The UMAP visualization of identity features shows a substantially broader distribution for FaceGen (red) than for FaceCap (blue).}
    \label{fig:evaluation-facegen}
    \vspace{-2mm}
\end{figure*}

\subsection{Training Details}

\textbf{Dataset.} We train our generalizable model on two complementary datasets: our high-quality captured FaceCap~\cite{peng2026flexavatar} dataset and the synthetic FaceGen dataset. The FaceCap training set contains 2,000 captured multi-view head identities, with 50 expressions and 30 viewpoints per identity. For RMS training, we select a subset of 20 expressions per identity from these 50 expressions. Following the data-generation strategy described in Sec.~\ref{sec:hybrid_training}, FaceGen provides approximately 10,000 synthetic multi-view head identities after manual curation, each with 50 sampled animation frames and 12 viewpoints. The two datasets are combined in the subsequent hybrid training of the static reconstruction and dynamic driving branches.
The FaceCap test identities are disjoint from the training identities and are excluded from RMS training and from all training and fine-tuning stages of the static reconstruction and dynamic driving branches.

\vspace{1mm}
\noindent{\textbf{Training.} }
We first adapt RMS to FaceCap using LoRA, then train the static reconstruction and dynamic driving branches in sequence.
Each branch undergoes mixed FaceCap--FaceGen training followed by FaceCap-only fine-tuning, with the static encoder and Gaussian decoder frozen throughout dynamic training.
Mixed-data training lasts 50 epochs per branch, followed by 10 epochs of FaceCap-only fine-tuning. The mouth-region LPIPS weight increases from 1 to 10 during fine-tuning. Additional training configurations are provided in the supplementary material.

\subsection{Comparison}

\noindent{\textbf{Baselines and Metrics.}}
On the NeRSemble test set, we evaluate FlexAvatar++ against recent one-shot avatar creation methods: LAM~\cite{he2025lam}, GAGAvatar~\cite{chu2024gagavatar}, and Portrait4D-v2~\cite{deng2024portrait4dv2}.
We additionally compare with the recent baselines FlexAvatar (Kirschstein et al.)~\cite{kirschstein2026flexavatar} and UIKA~\cite{wu2026uika} on the FaceCap test set, since both methods were trained on subsets of NeRSemble and evaluating them on NeRSemble would introduce train--test overlap.
We also compare against our previous work, FlexAvatar (Peng et al.)~\cite{peng2026flexavatar}, on both datasets.
We evaluate on 16 test identities from FaceCap and 16 test identities from NeRSemble. All test identities from both datasets are excluded from RMS training and from all training and fine-tuning stages of the static reconstruction and dynamic driving branches.

For self-reenactment, we assess reconstruction image quality using PSNR, SSIM, and LPIPS. We evaluate identity similarity using the cosine similarity of ArcFace features (CSIM)~\cite{deng2019arcface}, expression accuracy using average expression distance (AED), and motion accuracy using average keypoint distance (AKD) and average pose distance (APD)~\cite{deng2019accurate}.
For cross-identity reenactment, we report CSIM, AED, and APD.
To assess 3D consistency, we evaluate all methods on six viewpoints from the NeRSemble and FaceCap test sets (different from the protocol in~\cite{peng2026flexavatar}).
For each test identity, we select one frontal image as input to all methods. Our method uses the 13-frame RMS configuration for efficient avatar creation and reconstructs the avatar from $N=5$ synthesized views by default, using their known synthesis cameras; no additional captured views or user-provided camera parameters are used.

\vspace{1mm}
\noindent{\textbf{Qualitative results.}}
Fig.~\ref{fig:animation_gallery} shows animated avatars of diverse identities reconstructed from single in-the-wild portraits.
Figs.~\ref{fig:baseline1} and~\ref{fig:baseline2} compare our method with the baselines and highlight three advantages.
First, our method produces more faithful head geometry in side views, with fewer visible artifacts and geometric distortions, as shown in rows 1 and 4 of Fig.~\ref{fig:baseline1}.
Second, it better preserves identity-specific appearance, including facial shape and hairstyle, while transferring the driving expression, as shown in rows 5 and 6 of Fig.~\ref{fig:baseline2}.
Third, our results exhibit clearer expression-dependent details, such as facial wrinkles and teeth.
In particular, the latest baselines, FlexAvatar (Kirschstein et al.)~\cite{kirschstein2026flexavatar} and UIKA~\cite{wu2026uika}, produce less distinct dental structures in rows 1 and 3 of Fig.~\ref{fig:baseline2}, whereas our method recovers more clearly defined teeth and mouth-region details.

\vspace{1mm}
\noindent{\textbf{Quantitative Comparison.}}
Tables~\ref{tab:nersemble} and~\ref{tab:facecap} report quantitative results for self- and cross-identity reenactment.
Our method achieves the best performance across all reported metrics on both NeRSemble and FaceCap, demonstrating improvements in reconstruction quality and identity preservation, and also yields the lowest expression and pose errors.

\subsection{Evaluation}
\label{sec:Ablation}

\begin{table}[t]
    \centering
    \small
    \setlength{\tabcolsep}{5pt}
    \renewcommand{\arraystretch}{1.05}
    \begin{tabular}{lccc}
        \toprule
        Method & PSNR $\uparrow$ & LPIPS $\downarrow$ & SSIM $\uparrow$ \\
        \midrule
        w/o Position Map & 21.39 & 0.1577 & 0.8217 \\
        w/o Mouth Loss & 22.10 & 0.1295 & 0.8551 \\
        w/o FaceGen & 21.07 & 0.1469 & 0.8355 \\
        w/o RMS Input & 21.62 & 0.1311 & 0.8428 \\
        \midrule
        Ours (MobileUNet) & 22.26 & 0.1251 & 0.8672 \\
        Ours (full U-Net) & 22.34 & 0.1239 & 0.8701 \\
        \bottomrule
    \end{tabular}
    \caption{\textbf{Component ablation of FlexAvatar++.} Self-reenactment image quality on FaceCap under changes to position-map conditioning, mouth loss, FaceGen data, and RMS input views, using the protocol of Table~\ref{tab:facecap}.}
    \label{tab:component_ablation}
\end{table}

\begin{figure}[t]
    \centering
    \includegraphics[width=\linewidth]{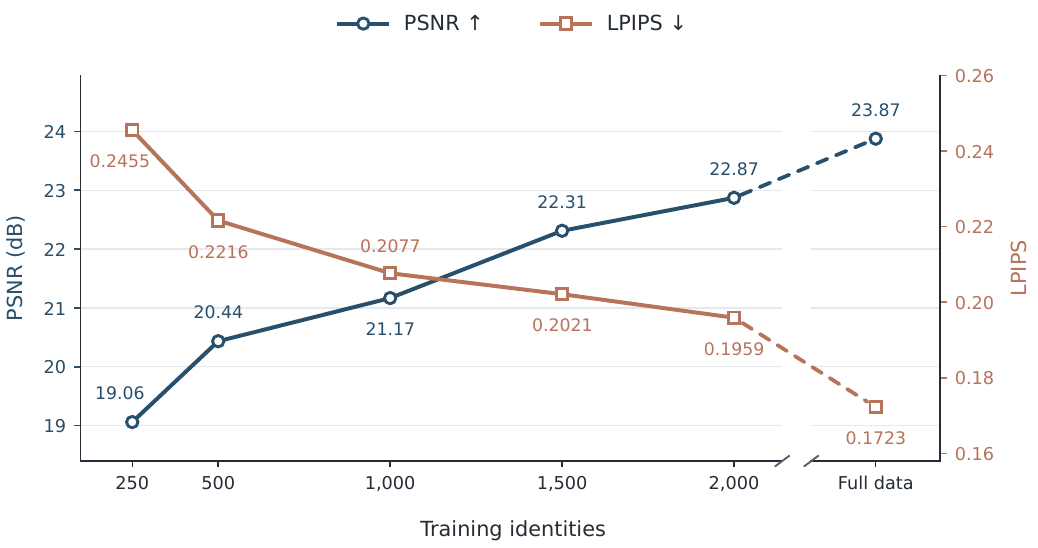}
    \vspace{-2mm}
    \caption{\textbf{Effect of training data scale.} PSNR (left axis) and LPIPS (right axis) on FaceCap test identities as the number of training identities increases.}
    \label{fig:id-num}
    \vspace{-3mm}
\end{figure}

\noindent{\textbf{Ablation on RMS components.}}
We evaluate RMS component ablations on FaceCap~\cite{peng2026flexavatar} using the 97-frame configuration, measuring generated-image quality with PSNR, SSIM, and LPIPS against the corresponding reference images.
As shown in Fig.~\ref{fig:ablationmvs} and Table~\ref{tab:performancewan}, camera trajectory interpolation helps preserve identity and appearance, while FLAME depth conditioning improves facial-profile fidelity in side views.
Removing either component degrades all three metrics, supporting the effectiveness of both designs.

\begin{figure}
        \centering
        \includegraphics[width=\linewidth]{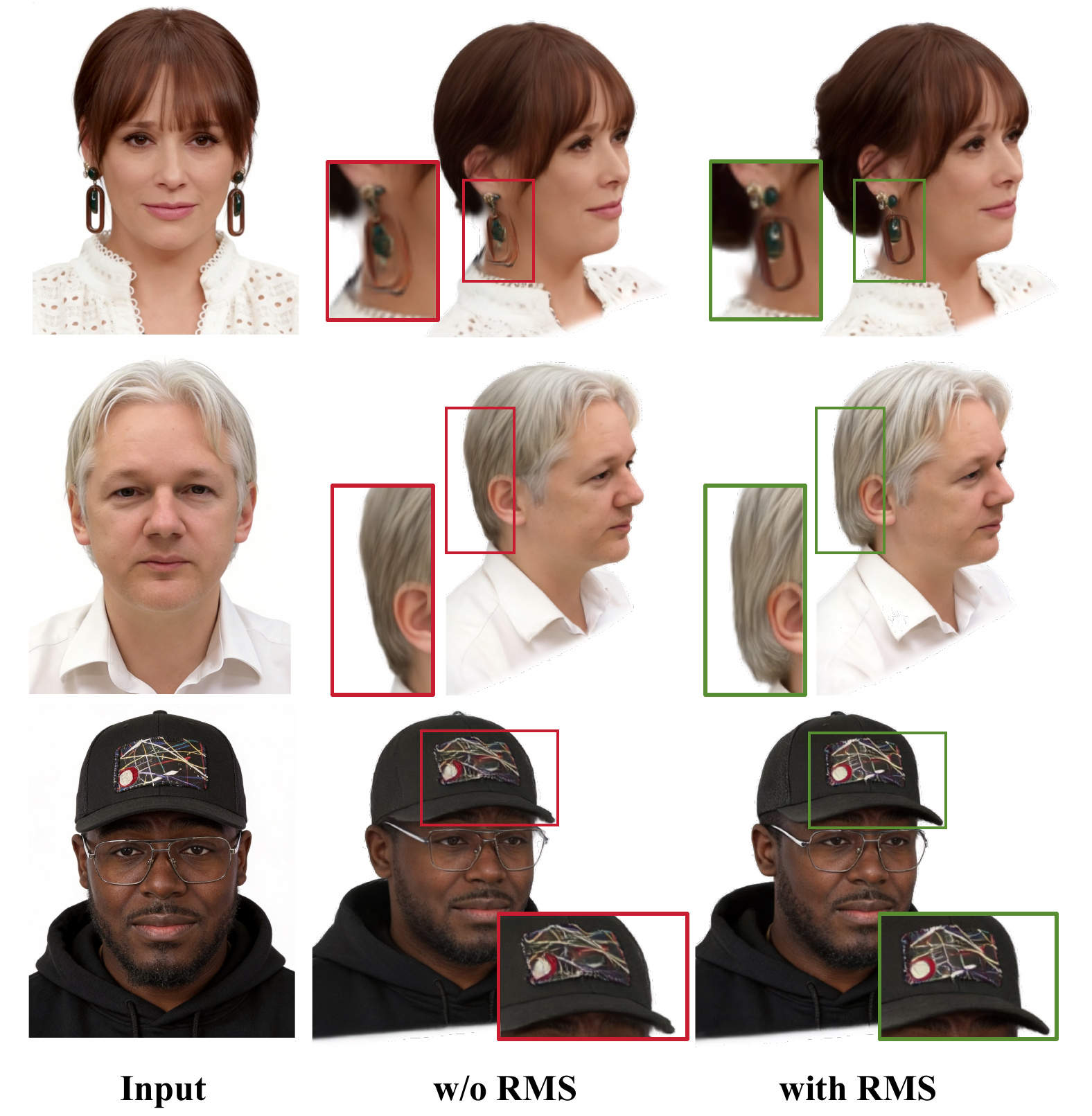}
        \vspace{-2mm}
        \caption{\textbf{Effect of RMS on reconstruction.} Comparison between direct single-image reconstruction and reconstruction using five RMS-generated views.}
        \label{fig:ab-rms-input}
\end{figure}

\noindent{\textbf{Effect of RMS-generated views on reconstruction.}}
Fig.~\ref{fig:ab-rms-input} compares direct reconstruction from the source portrait (w/o RMS) with reconstruction from five RMS-generated views of the same portrait (with RMS).
Without RMS, the illustrated results exhibit less distinct earring details in the first row, a smoother side-view hair appearance in the second row, and blurred hat textures in the third row.
The synthesized views provide additional visual cues for reconstruction, helping preserve these appearance details in the rendered avatars.

\begin{table}[t]
\centering
\small
\setlength{\tabcolsep}{4pt}
\renewcommand{\arraystretch}{1.1}
\begin{tabular}{lrrr}
\toprule
Module & FLOPs (G) & \shortstack{Laptop\\GPU (ms)} & \shortstack{PICO 4\\Ultra (ms)} \\
\midrule
Full U-Net & 80.051 & 3.952 & 45.8 \\
MobileUNet & 6.213 & 1.325 & 10.9 \\
Decoder & 12.969 & 0.628 & 5.2 \\
\bottomrule
\end{tabular}
\caption{\textbf{Per-frame driving cost.} FLOPs and inference latency of the dynamic drivers and the shared Gaussian decoder on a laptop GPU and a PICO 4 Ultra VR headset.}
\label{tab:mobileunet_speed}
\end{table}

\noindent{\textbf{MobileUNet.}}
Table~\ref{tab:mobileunet_speed} reports the computation and inference latency of the two drivers and the shared decoder.
Compared with full U-Net, MobileUNet reduces neural computation and achieves a $2.98\times$ speedup on the laptop GPU and a $4.20\times$ speedup on the PICO 4 Ultra headset.
The decoder is timed separately; these measurements describe per-module latency rather than complete rendering throughput. We also demonstrate two live applications that animate the reconstructed avatar in real time, following changes in facial expression, gaze, and head pose: one driven from a camera stream, and an on-device VR application in which the avatar is driven and rendered on a PICO 4 Ultra headset. Representative frames are shown in Figs.~S4 and~S5 of the supplementary material; the complete demonstrations are available in the supplementary video.
Table~\ref{tab:component_ablation} complements this efficiency comparison with an evaluation of rendered image quality. The MobileUNet and full U-Net variants obtain closely matched image-quality scores, with the full U-Net retaining a small advantage. Removing the position-map condition, mouth-region loss, FaceGen data, or RMS inputs degrades all three reported image-quality metrics relative to the complete MobileUNet model, supporting the contribution of each component.

\begin{figure}[t]
        \centering
        \vspace{-2mm}
        \includegraphics[width=\linewidth]{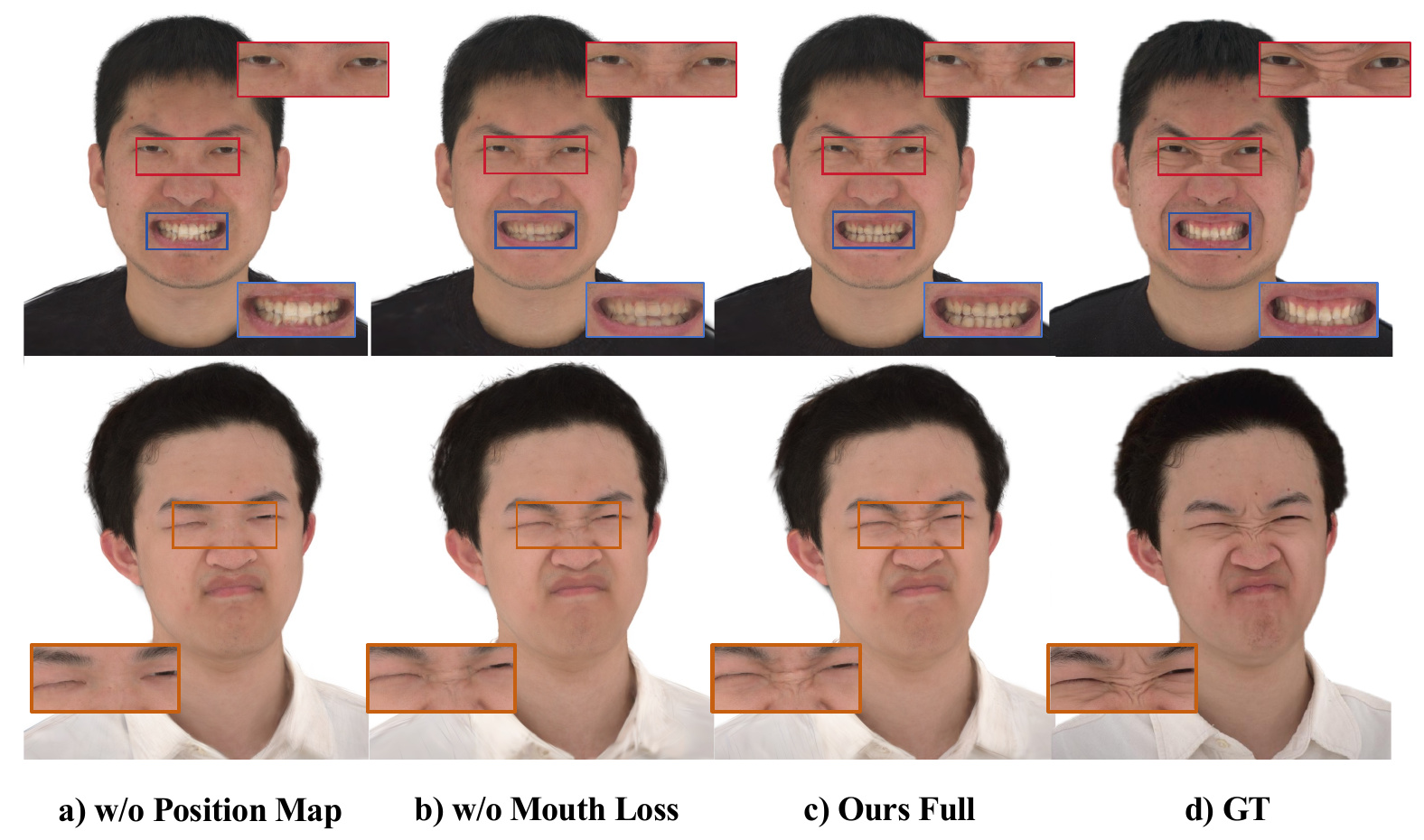}
        \vspace{-6mm}
        \caption{\textbf{Ablation of the position-map condition and mouth-region loss.} Comparisons of (a) replacing the position map with broadcast FLAME coefficients and (b) removing the mouth-region LPIPS loss against (c) the full model and (d) ground truth.}
        \label{fig:ablation1}
\end{figure}

\noindent{\textbf{Position Map.}}
We ablate position-map conditioning in the dynamic branch by replacing the differential UV position map with spatially broadcast FLAME coefficients while retaining the identity features.
Although both representations encode the driving expression, the position map provides local deformation cues at corresponding UV locations, whereas the broadcast coefficients provide the same global condition at every location.
As shown in Fig.~\ref{fig:ablation1}(a), replacing the position map produces smoother facial textures and less distinct wrinkles and teeth.
These results suggest that spatially localized guidance helps the dynamic branch capture fine-grained expression-dependent details.

\noindent{\textbf{Mouth Loss.}}
We remove the mouth-region LPIPS loss during dynamic-branch training while retaining the other objectives to evaluate its contribution to oral-detail reconstruction.
The mouth occupies only a small portion of the rendered image, making its fine structures difficult to emphasize through full-image supervision alone.
As shown in Fig.~\ref{fig:ablation1}(b), omitting the mouth loss produces less distinct teeth and blurred mouth-region details, whereas the full model yields clearer dental structures.
This comparison supports the use of targeted perceptual supervision to improve fine-grained oral appearance.

\vspace{1mm}
\noindent{\textbf{FaceGen-generated data.}}
We ablate FaceGen by training both the static reconstruction and dynamic driving branches on FaceCap only. As shown in Fig.~\ref{fig:facegen-vis}, incorporating FaceGen into training improves reconstruction of challenging appearances, preserving clearer details of hats, eyeglasses, and complex hairstyles.
The UMAP projection of ArcFace features in Fig.~\ref{fig:umap} shows that FaceGen (red) spans a substantially broader distribution than FaceCap (blue), providing qualitative evidence of its greater identity diversity.
Fig.~\ref{fig:id-num} examines the effect of training data scale: the first five settings use FaceCap subsets containing 250, 500, 1,000, 1,500, and 2,000 identities, respectively, while the full-data setting additionally includes FaceGen (approximately 10,000 identities). All settings are evaluated on static reconstructions of the FaceCap test identities.
Reconstruction quality improves as the number of FaceCap training identities increases, and adding FaceGen further improves reconstruction quality.
Together, these results support the benefits of increasing captured identity coverage and augmenting it with diverse synthetic data.
\vspace{-3mm}
\section{Discussion and Conclusion}

\noindent\textbf{Limitation.}
The framework focuses on head avatars and does not explicitly model the body or clothing. Its ability to handle lighting changes also remains limited. In addition, RMS still takes about 7 minutes per avatar on a single GPU, which smaller image generation models and diffusion acceleration could reduce to seconds.

\par
\smallskip
\noindent\textbf{Future Work.}
Future work will explore broader training data coverage, dedicated modeling of complex hair and non-head regions, and relightable avatar representations. The observed benefits of increasing training identities also motivate further scaling of the data engine.
\par
\smallskip
\noindent\textbf{Conclusion.}
We presented \textbf{FlexAvatar++}, a unified framework for reconstructing animatable Gaussian head avatars from a single image. RMS supplies same-expression views under known cameras for feed-forward reconstruction, while a lightweight dynamic branch predicts latent residuals that are decoded into dynamic Gaussians for direct rendering. Hybrid supervision combines captured and synthetic data to improve generalization. Experiments demonstrate the effectiveness of the framework in reconstruction quality, identity preservation, detailed animation, and inference efficiency.

\section*{Acknowledgments}
This work is conducted at ByteDance in collaboration with Tsinghua University.
The Tsinghua University authors are supported by the National Natural Science Foundation of China (NSFC) under Grant 62125107.
We sincerely thank the volunteers who provided their portraits and assisted with data collection.
All FaceCap participants provided written informed consent for data capture and research use. All real individuals whose images appear in this paper and its supplementary material have given permission for the publication of their images. Images of NeRSemble subjects are shown in accordance with the dataset's terms of use.
Codex and Claude Code were used only for English language editing of the manuscript; all content was reviewed and verified by the authors.
Seedream~4.5~\cite{seedream2025seedream4} was used to generate source portraits for the FaceGen training data.

\bibliographystyle{IEEEtran}
\bibliography{main}

\clearpage
\appendices
\setcounter{figure}{0}
\setcounter{table}{0}
\setcounter{equation}{0}
\renewcommand{\thefigure}{S\arabic{figure}}
\renewcommand{\thetable}{S\arabic{table}}
\renewcommand{\theequation}{S\arabic{equation}}

\section{Implementation Details}
\label{sec:supp_implementation}

\supppar{RMS.}
We implement reconstruction-oriented multi-view synthesis using the Wan2.1-Fun-14B-Control model\footnote{\url{https://huggingface.co/alibaba-pai/Wan2.1-Fun-14B-Control}} based on Wan~\cite{wan2025wan} and adapt its DiT backbone with LoRA~\cite{hu2021lora}.
The LoRA rank is 64, with the scaling parameter $\alpha=64$ following the default setting. Adaptation covers the query, key, value, and output projections of both self-attention and cross-attention, as well as the two feed-forward linear layers, in all 40 DiT blocks.
The input portrait is fitted with an off-the-shelf monocular method~\cite{giebenhain2025pixel3dmm} to estimate FLAME and source-camera parameters.

Both RMS configurations generate $752\times1024$ frames (width $\times$ height) with the source expression fixed.
In the dense 97-frame configuration used for FaceGen, 17 transition frames move from the estimated source-camera pose to a horizontal orbit, followed by 80 frames covering a full $360^\circ$ rotation; the 13-frame configuration for avatar creation uses 5 transition and 8 orbital frames.
Inference uses 50 sampling steps, a classifier-free guidance scale of 5.0, and a LoRA merge strength of 1.0.
RMS adaptation optimizes only the LoRA parameters, keeping the DiT weights, VAE, and text/image encoders frozen, and uses AdamW (learning rate $10^{-4}$, weight decay 0.01), a per-GPU batch size of 1 without gradient accumulation, and BF16 precision.
Training runs for five epochs on 97-frame sequences and takes approximately two days on eight GPUs with 80\,GB of memory each.

\supppar{Avatar creation time.}
Using the 13-frame configuration, the RMS stage takes approximately 7 minutes on a single GPU with 80\,GB of memory. The subsequent static reconstruction stage takes less than 1 second. Once created, the avatar supports real-time animation without rerunning RMS or static reconstruction.

\begin{table*}[t]
\centering
\caption{Network architecture and hyperparameters. Spatial dimensions are reported as height $\times$ width $\times$ channels. The Gaussian decoder is shared by the static and dynamic branches.}
\label{tab:supp_architecture}
\footnotesize
\setlength{\tabcolsep}{12pt}
\renewcommand{\arraystretch}{1.0}
\begin{tabular*}{\textwidth}{@{\extracolsep{\fill}}lll}
\toprule
Module & Hyperparameter & Value \\
\midrule
\multirow{7}{*}{Image Encoder}
 & Input image size & $H\times W$ (variable resolution) \\
 & Input view number & 1--10 (training), 5 (evaluation) \\
 & Patch size / stride & $7\times7$ / 7 \\
 & Patch embedding dimension & 256 \\
 & Pl\"ucker ray channels & 6 \\
 & Residual / bottleneck blocks & 2 / 4 \\
 & Output tokens per view & $\lceil H/14\rceil\lceil W/14\rceil\times512$ \\
\midrule
\multirow{6}{*}{Head Query Aggregation}
 & Head Query tokens & $4096\times512$ \\
 & Query grid resolution & $64\times64$ \\
 & Transformer blocks / attention heads & 8 / 8 \\
 & FFN hidden dimension & 1024 \\
 & UV positional encoding MLP & $2\rightarrow512\rightarrow512$ \\
 & Output latent dimension & $64\times64\times512$ \\
\midrule
\multirow{7}{*}{Gaussian Decoder}
 & Input latent dimension & $64\times64\times512$ \\
 & Stem channels & 128 \\
 & Upsampling-stage channels & 64, 32 \\
 & Upsampling method / ratio & Nearest neighbor / $\times4$ \\
 & Convolutional layers & 11 \\
 & UV feature map & $256\times256\times32$ \\
 & Gaussian attribute map & $256\times256\times23$ \\
\midrule
\multirow{3}{*}{Latent Upsampler}
 & Input dimension & $64\times64\times512$ \\
 & Intermediate feature map & $128\times128\times128$ \\
 & Output dimension & $256\times256\times32$ \\
\midrule
\multirow{7}{*}{MobileUNet}
 & Encoder backbone & MobileNetV3-Large \\
 & U-Net decoder channels & 192, 96, 48, 32 \\
 & Differential position map & $256\times256\times3$ \\
 & Pose dimension & 12 \\
 & Concatenated input / output channels & 47 / 32 \\
 & Residual projection & $1\times1$ convolution, $32\rightarrow512$ \\
 & Output latent residual & $64\times64\times512$ \\
\midrule
\multirow{3}{*}{Neutralization}
 & Input / output latent dimension & $64\times64\times512$ \\
 & U-Net channel widths & 64, 96, 128 \\
 & Downsampling / upsampling stages & 2 / 2 \\
\bottomrule
\end{tabular*}
\end{table*}

\supppar{Network architecture.}
Table~\ref{tab:supp_architecture} summarizes the reconstruction and animation modules.
The image encoder first applies a $7\times7$ patch-embedding convolution with stride 7 to RGB images. Six-channel Pl\"ucker ray features are concatenated with the resulting 256-channel patch features, followed by residual and bottleneck convolutional blocks.
Images are padded on the right and bottom to multiples of seven before patch embedding, and the first residual block downsamples the feature map by a factor of two.
Each view therefore produces $\lceil H/14\rceil\lceil W/14\rceil$ tokens of dimension 512.
The $64\times64$ learnable Head Query grid receives an additive positional embedding computed from UV coordinates by an MLP.
Eight Transformer blocks aggregate the image tokens and refine the Head Query features, following the block formulation described in the main paper.

The shared Gaussian decoder reduces the latent channels from 512 to 128 with a $1\times1$ convolution, followed by two $3\times3$ convolutions.
Two nearest-neighbor upsampling stages increase the spatial resolution to $128\times128$ and $256\times256$, while reducing the channels to 64 and 32, respectively.
A feature convolution and geometry/appearance heads produce position offsets, rotations, scales, opacities, and first-order spherical harmonics coefficients, with 3, 4, 3, 1, and 12 channels, respectively.
Invalid UV texels are removed before rendering, leaving a total of 56,875 valid Gaussians.

\supppar{Expression neutralization.}
The auxiliary neutralizer maps a single source-expression latent to a neutral-expression latent of the same identity.
For each training identity in FaceCap, we select a neutral expression and use the frozen reconstruction encoder to extract its latent representation, together with latents of other expressions of the same identity. These pairs supervise a mapping from expressive latents to the corresponding neutral latent.
The neutralizer receives a single $64\times64\times512$ latent tensor and is applied to every source latent regardless of its expression; the neutral-input preservation term below keeps already-neutral latents nearly unchanged. Its output is cached as the reference for subsequent animation.

The module is a residual Tiny U-Net with channel widths 64, 96, and 128, comprising approximately 1.95M parameters.
Two strided-convolution stages reduce the spatial resolution from $64\times64$ to $16\times16$; two bilinear upsampling stages restore it with skip connections.
The output head projects the features to 512 channels and is initialized to zero, so that the network initially implements an identity mapping.
The predicted residual is added to the input latent.

Let $z_e$ and $z_n$ denote the paired expressive and neutral latents, and let $\hat z_n=\mathcal N(z_e)$.
We use a Smooth L1 alignment term, a neutral-input preservation term, and an idempotence term:
\begin{equation}
\begin{aligned}
\mathcal L_{\mathrm{align}}&=\ell_{\mathrm{SL1}}(\hat z_n,z_n),\\
\mathcal L_{\mathrm{preserve}}&=\ell_{\mathrm{SL1}}(\mathcal N(z_n),z_n),\\
\mathcal L_{\mathrm{idem}}&=\ell_{\mathrm{SL1}}\bigl(\mathcal N(\operatorname{sg}(\hat z_n)),
\operatorname{sg}(\hat z_n)\bigr),
\end{aligned}
\end{equation}
where $\operatorname{sg}$ denotes stop-gradient.
An additional LPIPS term~\cite{zhang2018lpips} supervises the rendered neutral output at full and half resolution.
The weights of these four terms are 100, 1, 1, and 0.1, respectively.
The reconstruction encoder and Gaussian decoder remain frozen during neutralizer training.
We train the neutralizer using AdamW with a learning rate of $10^{-4}$, weight decay of $10^{-8}$, BF16 precision, a per-GPU batch size of 14 on eight GPUs (an effective batch size of 112), and gradient clipping at a norm of 1.

\supppar{Motion conditioning.}
The driving position map is the difference between expression-deformed and canonical FLAME position maps, with pose held canonical during its construction.
Neck, jaw, and left/right eye poses are supplied separately as a 12-dimensional vector broadcast over UV space.
The reference latent is upsampled from $64\times64\times512$ to $256\times256\times32$ and concatenated with the three-channel position map and 12-channel pose map.
The resulting 47-channel input is processed by MobileUNet.
Its 32-channel output is bilinearly downsampled to $64\times64$ and projected to 512 channels with a $1\times1$ convolution before residual addition.
The reference latent and its upsampled features are cached per identity.

\supppar{Data construction.}
FaceCap provides 2,000 training identities with 50 expressions per identity.
For RMS training, we select 20 expressions per identity, reconstruct each identity-expression instance from captured multi-view observations, and re-render it along the interpolated trajectory.
RGB supervision and FLAME depth conditions use the same cameras.
FaceGen source portraits combine images from FFHQ~\cite{karras2019stylegan} and images generated using Seedream 4.5~\cite{seedream2025seedream4}. All source portraits undergo face cropping and background segmentation.
We use 12 target viewpoints sampled uniformly within $\pm90^\circ$ of the frontal view along the RMS orbit; they are independent of the FaceCap camera layout.
We preconstruct ten standardized driving sequences by reconstructing FaceCap recordings as Gaussian head avatars and re-rendering them at these 12 viewpoints, and share this set across synthetic identities.
From the dense 97-frame RMS sequence of each source portrait, the frames at the same 12 viewpoints are animated using a portrait-animation method~\cite{guo2024liveportrait} with shared temporal correspondence across views.
For each identity, we select 50 frames across the ten driving sequences. We manually curate the dataset at the identity level, excluding cases where the head occupies too small a portion of the image, is incompletely visible, or generation fails. After curation, FaceGen contains approximately 10,000 identities.

\supppar{Training settings.}
We train the framework sequentially: RMS is adapted first, followed by the static reconstruction branch and then the dynamic driving branch.
While RMS is adapted in a single stage, as described in the main paper, each of the two branches is trained in two stages: 50 epochs on mixed FaceCap and FaceGen data, and then 10 epochs of fine-tuning on FaceCap alone with stronger mouth-region supervision.
Throughout both stages, a branch is trained on eight GPUs with 80\,GB of memory each and a per-GPU batch size of 4 (an effective batch size of 32, without gradient accumulation), and the number of input views is sampled uniformly from $\{1,\ldots,10\}$.
In the mixed-data stage, FaceCap and FaceGen are sampled in proportion to their identity counts (2,000 vs.\ 10,000, roughly $1:5$).
When training the dynamic branch, we freeze the static encoder and Gaussian decoder and update only MobileUNet, the latent upsampler, and the output adaptation module.
Both branches are optimized with AdamW at a fixed learning rate of $3\times10^{-5}$ and a weight decay of $10^{-8}$ in BF16 precision, without learning-rate warmup or decay.
The mouth-region LPIPS loss, computed within face-parsing masks, is weighted by 1 in the mixed-data stage and raised to 10 during fine-tuning. All other loss weights stay fixed across stages: 1, 0.1, and 0.2 for the image L1, SSIM, and full-image LPIPS terms; 0.01 and 1 for the static position and scale regularizers; and 10 for the dynamic latent loss.

\begin{figure*}[p]
\centering
\includegraphics[width=1\textwidth,height=0.92\textheight,keepaspectratio]{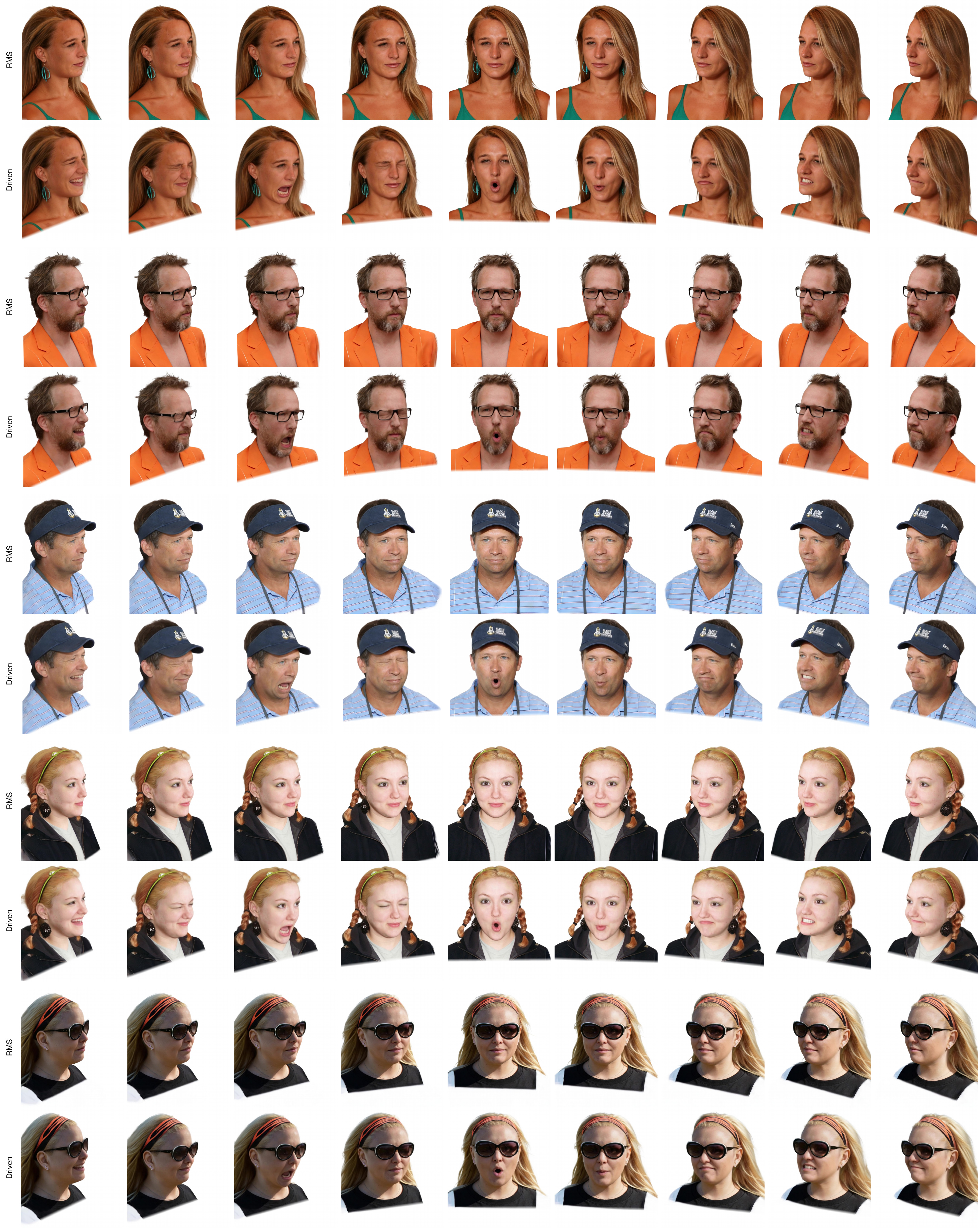}
\caption{Examples of synthetic data construction. For each identity, the upper row shows RMS results and the lower row shows the corresponding driven images. Columns follow progressively changing viewpoints; driven expressions vary across columns.}
\label{fig:supp_facegen_data}
\end{figure*}
\begin{figure*}[p]
\centering
\includegraphics[width=1\textwidth,height=0.92\textheight,keepaspectratio]{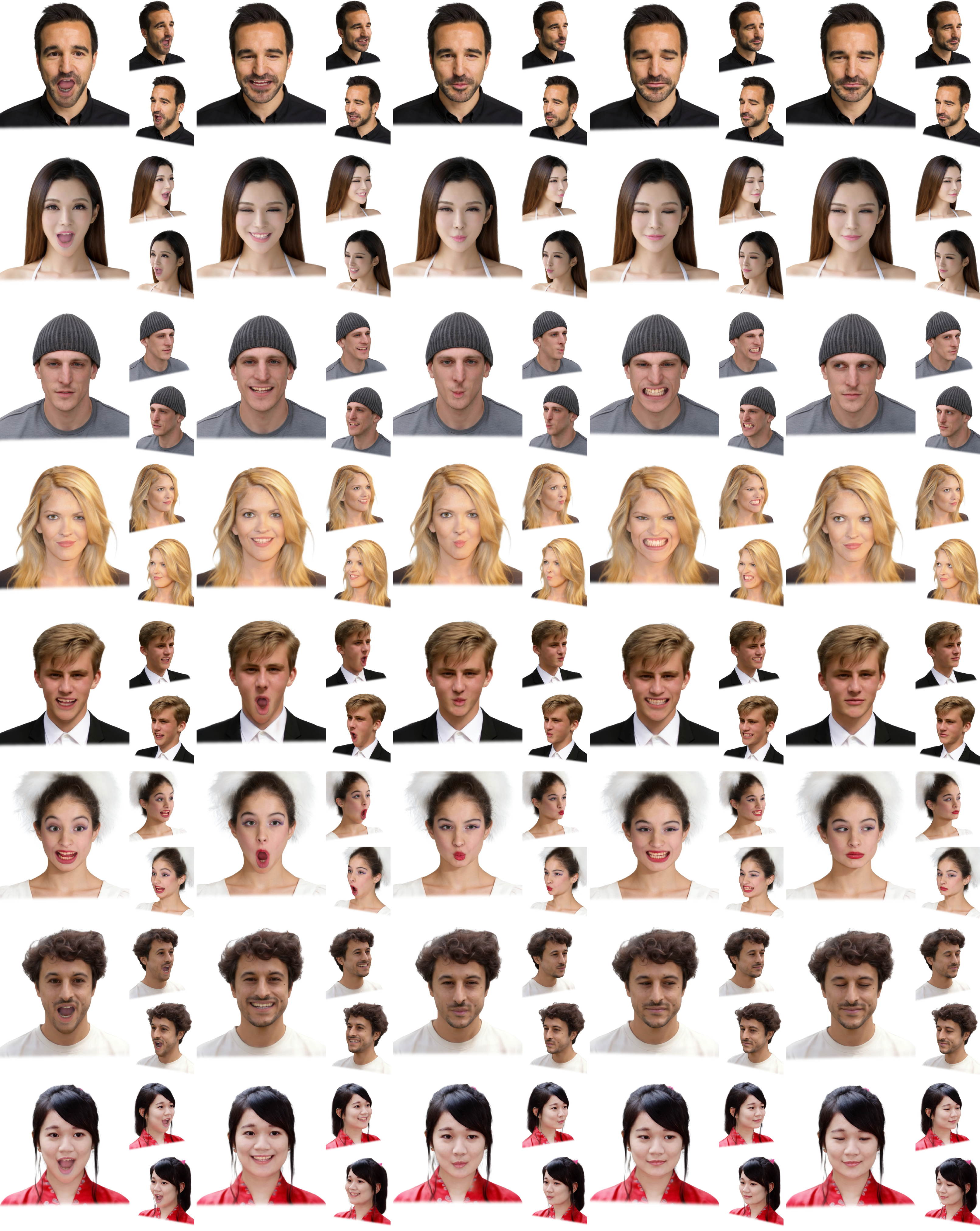}
\caption{Multi-view animation examples across eight identities. Each pair of adjacent rows shares the same driving frame in each column. Each example contains a frontal rendering and two smaller side views.}
\label{fig:supp_dynamic_examples}
\end{figure*}
\begin{figure*}[p]
\centering
\includegraphics[height=0.92\textheight,keepaspectratio]{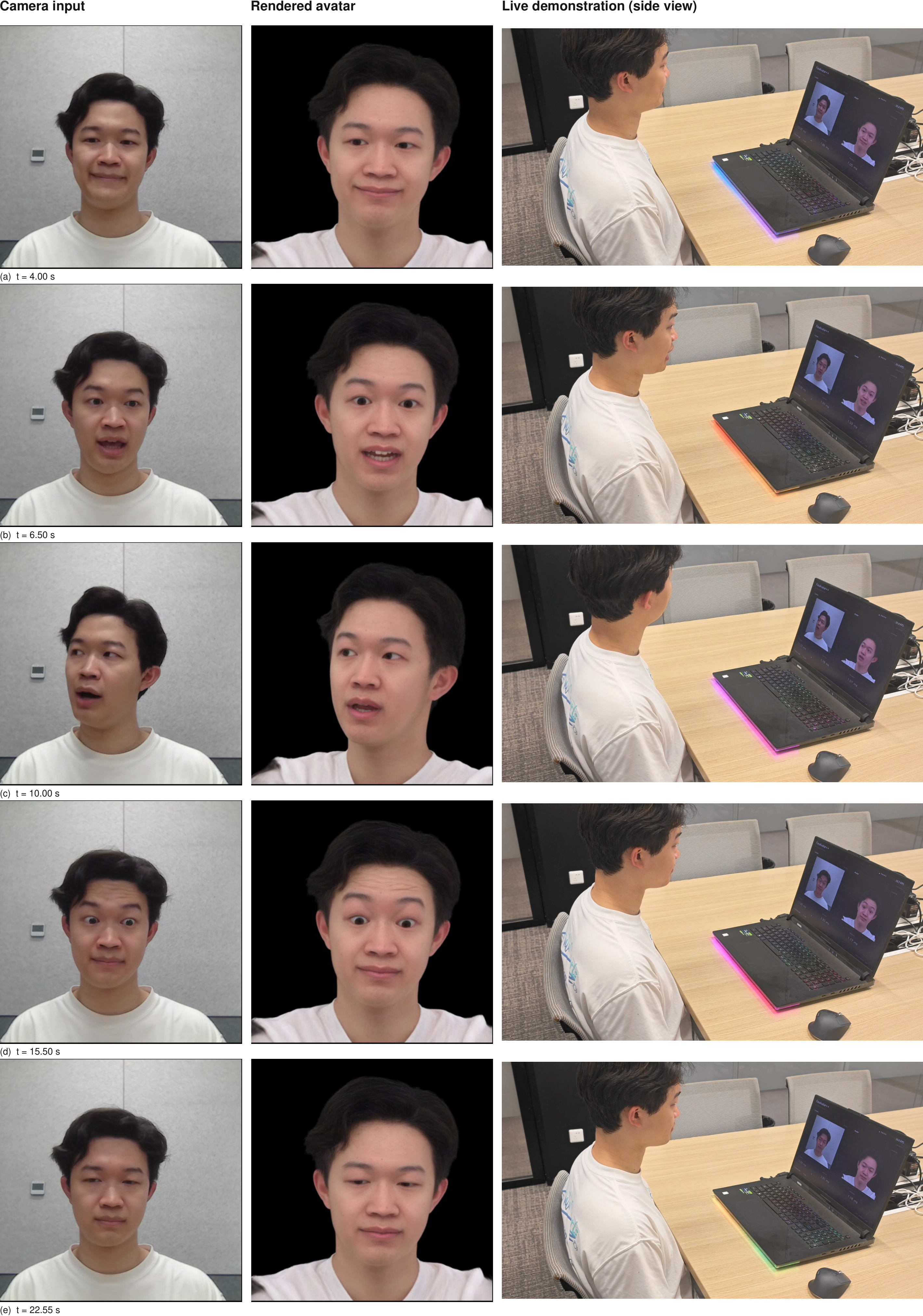}
\caption{Our live demo application at five timestamps. Columns show the camera input, rendered avatar, and a side view of the demonstration setup. See the supplementary video for the complete demonstration.}
\label{fig:supp_live_demo}
\end{figure*}
\begin{figure*}[t]
\centering
\includegraphics[width=0.68\textwidth]{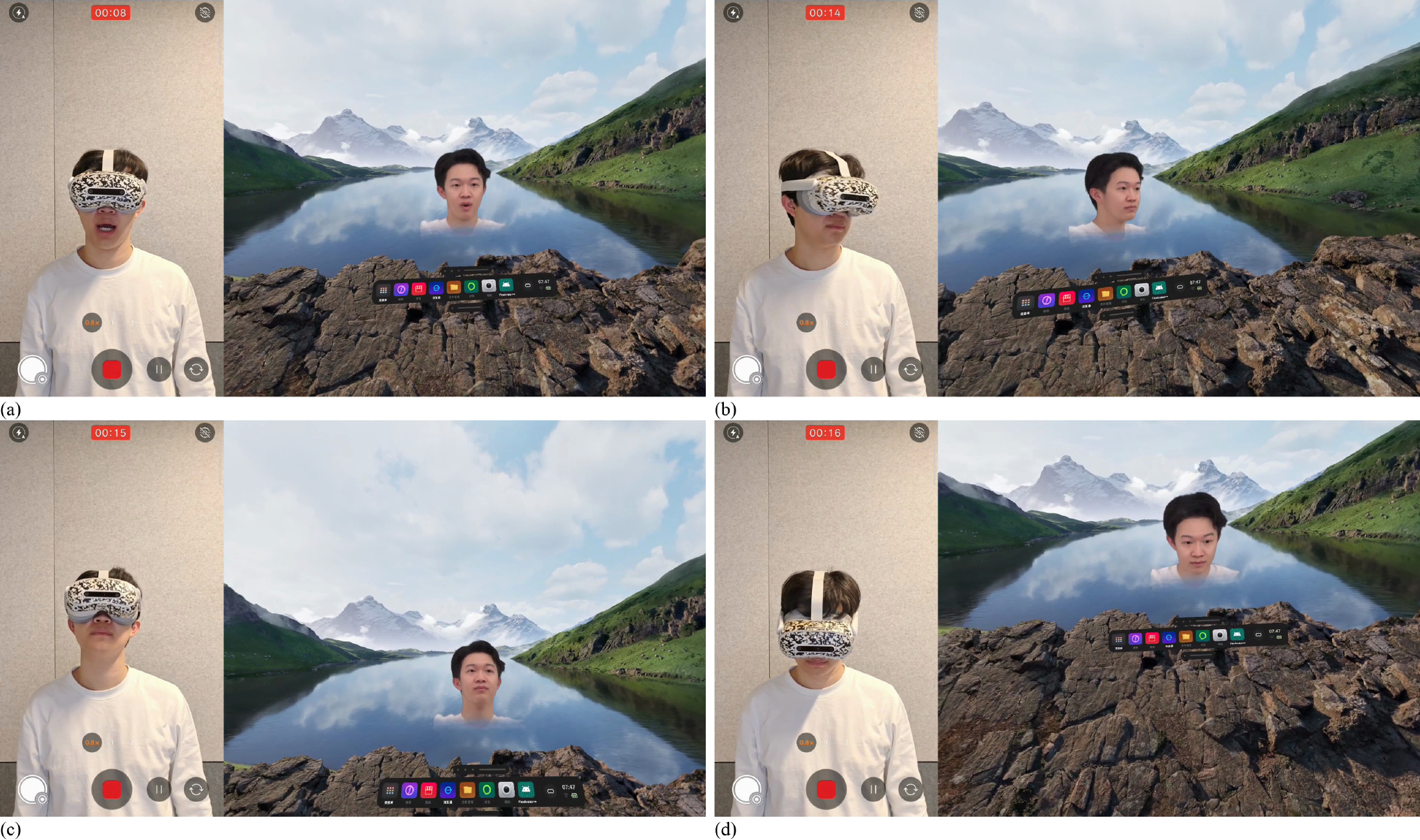}
\caption{Four frames from the on-device VR demonstration, in which the avatar is driven and rendered on a PICO 4 Ultra headset. Each frame shows the headset wearer on the left and the corresponding view inside the headset on the right.}
\label{fig:supp_vr_demo}
\end{figure*}
\begin{figure*}[t]
\centering
\includegraphics[width=0.70\textwidth]{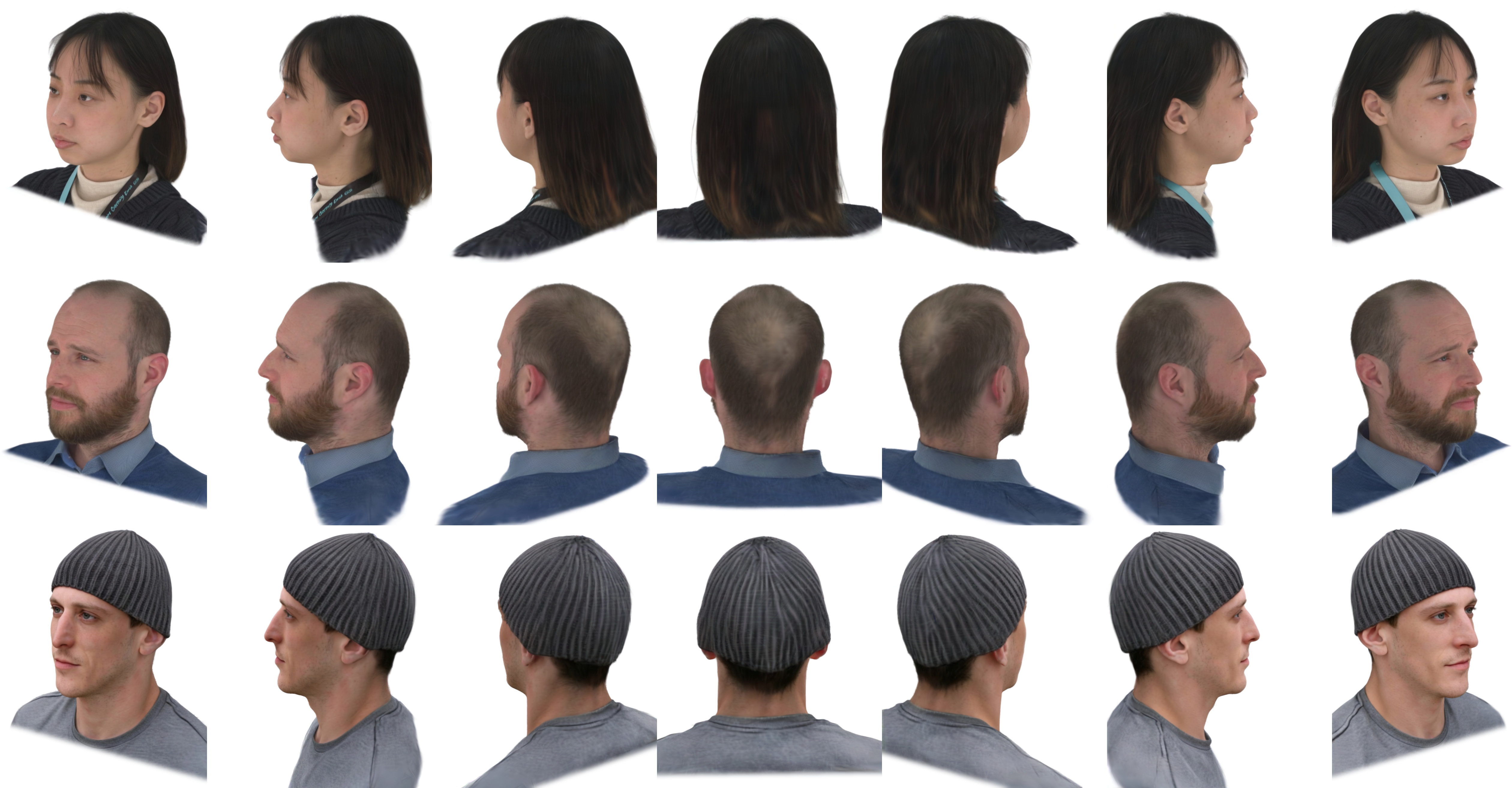}
\caption{Full-head static reconstruction results on FaceCap, NeRSemble, and in-the-wild portraits, showing facial details and rear-head appearance.}
\label{fig:supp_fullhead_refined}
\end{figure*}

\section{Additional Experiments}
\label{sec:supp_experiments}

\supppar{Synthetic data examples.}
Fig.~\ref{fig:supp_facegen_data} shows five synthetic identities before and after view-matched animation. The RMS images retain the source expression across viewpoints, while the driven images introduce different facial expressions at the corresponding views.

\supppar{Ablation settings.}
Component ablations are evaluated on FaceCap. The position-map ablation is applied to the dynamic branch, retains identity features and replaces the differential UV position map with spatially broadcast FLAME coefficients.
The mouth-loss ablation removes the mouth-region LPIPS term during dynamic-branch training while retaining the other objectives. The FaceGen ablation removes synthetic data from both static reconstruction and dynamic driving training, so that both branches are trained on FaceCap only.
RMS component ablations use the 97-frame configuration on FaceCap and evaluate generated-image quality rather than downstream reconstruction quality.
The RMS-input comparison evaluates direct reconstruction from one source portrait against reconstruction using five synthesized views of the same portrait.

\supppar{Multi-view animation.}
Fig.~\ref{fig:supp_dynamic_examples} presents selected expressions and gaze changes across eight identities, with three viewpoints for each driving condition.

\supppar{Live demo application.}
Fig.~\ref{fig:supp_live_demo} shows our live demo application at five timestamps. Each row pairs the camera input with the rendered avatar and an external side view of the demonstration setup. The examples show the avatar following changes in facial expression, gaze, and head pose during live camera capture. Fig.~\ref{fig:supp_vr_demo} shows an on-device VR application, in which the avatar is driven and rendered on the headset as the wearer changes expression, turns to the side, and looks up and down. The complete demonstration is provided in the supplementary video.

\supppar{Full-head visualization.}
As shown in Fig.~\ref{fig:supp_fullhead_refined}, given five synthesized views, our model reconstructs each avatar in a single feed-forward pass, recovering both facial details and the back of the head.

\end{document}